\documentclass{article}
\usepackage{microtype}
\usepackage{graphicx}
\usepackage{subcaption}
\usepackage{booktabs,multirow,array}
\usepackage{colortbl}
\usepackage{tabularx}
\usepackage{hyperref}
\usepackage{xurl}

\usepackage[preprint]{icml2027}
\usepackage{amsmath}
\usepackage{amssymb}
\usepackage{mathtools}
\usepackage{amsthm}
\usepackage{enumitem}
\usepackage[capitalize,noabbrev]{cleveref}

\theoremstyle{plain}
\newtheorem{proposition}{Proposition}
\theoremstyle{definition}
\newtheorem{definition}{Definition}

\newcommand{\sys}{InvariKV}
\newcommand{\pC}{p_{\mathcal{C}}}

\newcommand{\grouprow}{\rowcolor[rgb]{1,0.90,0.82}}
\newcommand{\otherrow}{\rowcolor[rgb]{1,0.95,0.90}}
\newcommand{\oursrow}{\rowcolor[rgb]{0.92,0.97,0.91}}
\newcommand{\badcell}[1]{\cellcolor[rgb]{1,0.84,0.76}\textcolor[rgb]{0.72,0.08,0.05}{\textbf{#1}}}
\newcommand{\goodcell}[1]{\cellcolor[rgb]{0.79,0.91,0.78}\textcolor[rgb]{0.04,0.40,0.12}{\textbf{#1}}}
\newcommand{\badtext}[1]{\textcolor[rgb]{0.72,0.08,0.05}{\textbf{#1}}}
\newcommand{\ourscell}[1]{\cellcolor[rgb]{0.92,0.97,0.91}#1}
\newcommand{\ourshead}{\textcolor[rgb]{0.04,0.40,0.12}{\textbf{\sys}}}
\newcommand{\tabgroup}[2]{\rowcolor[gray]{0.92}\multicolumn{#1}{c}{\textbf{#2}}}
\newcolumntype{C}{>{\centering\arraybackslash}X}
\newcommand{\tabstyle}{\setlength{\aboverulesep}{0pt}\setlength{\belowrulesep}{0pt}\renewcommand{\arraystretch}{1.2}}
\setlist{itemsep=1pt plus 1pt,topsep=3pt plus 1pt minus 1pt,leftmargin=*}

\newcommand{\paperauthor}[2]{\mbox{#1\textsuperscript{#2}}}
\newcommand{\paperaffil}[2]{\mbox{\textsuperscript{#1}#2}}
\newcommand{\paperauthors}{%
  \hypersetup{pdfsubject={},pdfauthor={Shankai Chen, Jun Ouyang, Zixiao Jin, Xin Dong, Siyu Zhu, Haisheng Fu, Jiachun Liao, Yang He, Jie Liang}}%
  {\centering\large
    \paperauthor{Shankai Chen}{1,2}\quad
    \paperauthor{Jun Ouyang}{1,5}\quad
    \paperauthor{Zixiao Jin}{1}\quad
    \paperauthor{Xin Dong}{1,5}\quad
    \paperauthor{Siyu Zhu}{1}\\
    \paperauthor{Haisheng Fu}{3}\quad
    \paperauthor{Jiachun Liao}{1}\quad
    \paperauthor{Yang He}{4}\quad
    \paperauthor{Jie Liang}{1,*}\\
    \paperaffil{1}{Eastern Institute of Technology, China}\quad
    \paperaffil{2}{University of Pennsylvania}\\
    \paperaffil{3}{University of British Columbia}\quad
    \paperaffil{4}{Institute of High Performance Computing, Singapore}\\
    \paperaffil{5}{University of Science and Technology of China}\par}}

\icmltitlerunning{InvariKV: A Fast, Bit-Reproducible Inference System for Long Reasoning Chains}

\begin{document}

\twocolumn[
  \icmltitle{InvariKV: A Fast, Bit-Reproducible Inference System\\
    for Long Reasoning Chains}

  \ificmlshowauthors
    \paperauthors
  \else
    \begin{icmlauthorlist}
      \icmlauthor{Anonymous Authors}{anon}
    \end{icmlauthorlist}
    \icmlaffiliation{anon}{Anonymous Institution}
    \icmlcorrespondingauthor{Anonymous Author}{anon.email@domain.com}
  \fi

  \icmlkeywords{KV cache compression, speculative decoding, reproducibility, batch invariance, LLM serving}

  \ificmlshowauthors\vskip 0.17in\else\vskip 0.3in\fi
]

\makeatletter
\ificmlshowauthors
  \icml@noticeprintedtrue
  {\let\thefootnote\relax\footnotetext{\hspace*{-\footnotesep}\textsuperscript{*}Corresponding author. \textit{Preprint.}}}
\else
  \printAffiliationsAndNotice{}
\fi
\makeatother

\begin{abstract}
Serving engines now offer reproducible inference: a request and seed give the same output at any load. It matters most on long reasoning chains, where load alone moves a 4B model's AIME score in vLLM between 38 and 47 of 60, but it costs speed: there vLLM's and SGLang's reproducible modes hold only if concurrency is capped to avoid preemption, and are then 8--10$\times$ slower than vLLM's fastest mode. Compressed KV caches, speculative decoding and dynamic scheduling would win the speed back, but together make outputs depend on the schedule: even with batch-invariant numerics, all 45 AIME chains that evict diverge when the tokens per step change. With reproducibility as the design constraint, \sys{} co-designs a 4-bit evicting cache, a multi-position kernel and scheduling for \emph{schedule invariance}: the cache state depends only on committed tokens. We prove this makes speculation exact and give five sufficient rules, all needed in ablation; the three for the cache cost 3\% of throughput. At a preset slot count, outputs are bit-identical across loads, step sizes and preemption in every test, on six models and up to 64k tokens. At 4B, \sys{} is 1.59--1.68$\times$ faster than our engine with an FP8 cache, which is also reproducible. On long chains under memory pressure, it even beats vLLM's fastest, non-reproducible mode by 1.08--1.32$\times$. Seed-averaged accuracy stays within 1.1 points of a full cache.

\end{abstract}

\section{Introduction and Motivation}
\label{sec:intro}

\suppressfloats[t]
\begin{figure}[t]
\centering
\includegraphics[width=\linewidth]{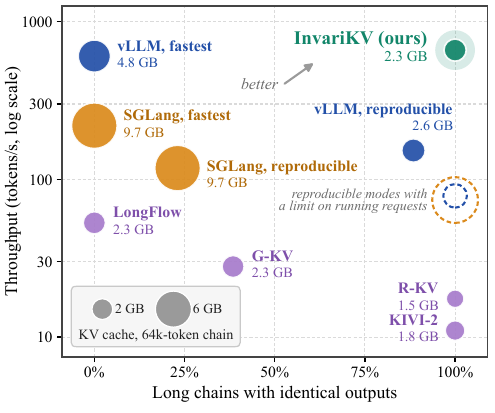}
\caption{Speed and reproducibility on long AIME chains (Qwen3-VL-4B, \cref{tab:repro}). Horizontal axis: chains whose output stays identical when the same requests are served differently. Compression methods run at the batch size their authors' code allows, which is one for R-KV and KIVI-2.}
\label{fig:teaser}
\end{figure}

\begin{figure}[t]
\centering
\includegraphics[width=\linewidth]{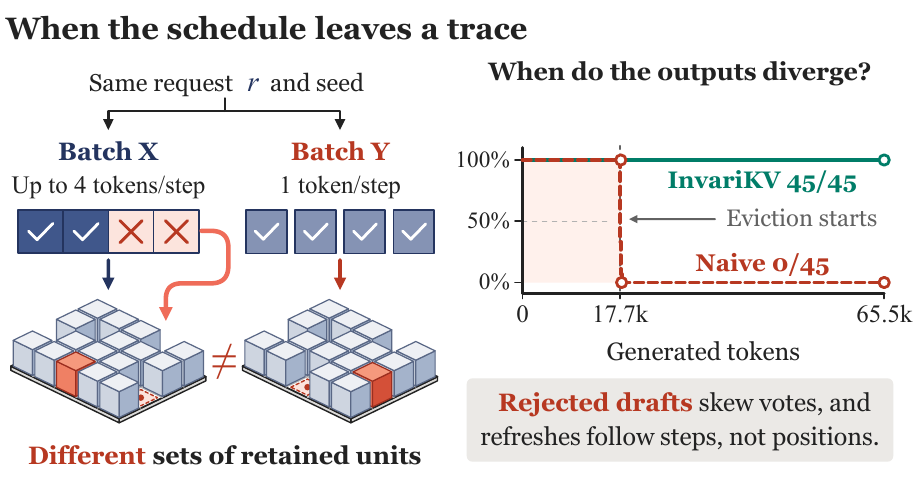}
\caption{The problem. When a cache evicts by score, what it keeps depends on the schedule, so one request with one seed gives two different outputs. The plot shows the share of 45 evicting AIME chains whose outputs under two schedules are still identical; naive eviction is \sys{} without its eviction rules (\cref{sec:two-schedules}).}
\label{fig:problem}
\end{figure}

\paragraph{Cost and instability of long reasoning chains.}
Reasoning models generate tens of thousands of tokens per problem: 26 of 60 AIME 2024/2025 chains of Qwen3-VL-4B-Thinking exceed 32k. At these lengths the KV cache, not the weights, limits batch size and speed.

Long chains are also the least stable: one early difference changes everything after it. Across 12 combinations of GPUs and batch sizes, a 7B reasoning model's greedy AIME accuracy has a standard deviation of 9.15 points, and its answer length per problem one of about 9,200 tokens, against 120--210 for non-reasoning models~\citep{yuan2025fp32}. With a compressed cache, the schedule alone can change an output (\cref{fig:problem}).

\paragraph{Demand for reproducible inference.}
This instability arises mainly because kernels compute a request differently depending on its batch. Batch-invariant kernels remove it~\citep{tmblog}, in recent work at 1.04--1.17$\times$ a standard engine's latency~\citep{detent}, and vLLM and SGLang now ship reproducible modes~\citep{sglangdet,vllmbi}.

With fixed settings, an engine should give a request the same output at any load, so that scores hold in deployment and requests can be debugged and audited~\citep{vllmrfc}. In reinforcement learning (RL), some stacks match rollouts to the trainer bit for bit~\citep{tmblog,sglangdet,vllmrl,milestop}, even for agent trajectories averaging 57k tokens~\citep{vllmrl}; with a lossy cache, we aim for rollouts that can be recomputed exactly.

\paragraph{Reproducibility of existing systems on long chains.}
We serve the same long math problems twice, changing only the conditions around them (\cref{tab:repro}). In the fastest modes of vLLM and SGLang, no long chain survives a change of workload: outputs diverge within 30--349 tokens, and up to 6 of 26 answers flip between right and wrong; across 13 server loads, 26 of 60 flip in vLLM, which solves 38--47, while \sys{} always solves the same 41.

The reproducible modes still fail under memory pressure, where a request that loses its cache is recomputed and may leave its path (\cref{app:other-systems}). Both keep all 26 chains only if so few requests run that every chain fits, and are then 8--10$\times$ slower than vLLM's fastest mode (\cref{fig:teaser}). Among compression methods, LongFlow's outputs change even on a rerun, and G-KV's with its batch companions.

\begin{table*}[t]
\centering\small
\caption{Long chains when the same requests are served differently. Each row compares runs that differ only in the listed change, with the same seeds, on long math problems and Qwen3-VL-4B-Thinking unless another model is named. An answer flips when it is right in one run and wrong or unfinished in the other. Throughput is measured at equal memory, for the long problems alone and for the whole set.}
\label{tab:repro}
\setlength{\tabcolsep}{4.5pt}
\setlength{\aboverulesep}{0pt}\setlength{\belowrulesep}{0pt}
\renewcommand{\arraystretch}{1.2}
\begin{tabular}{llcccc}
\toprule
 & & & \textbf{Answers} & \multicolumn{2}{c}{\textbf{Throughput (tokens/s)}} \\
\cmidrule(l){5-6}
\textbf{System} & \textbf{What changes} & \textbf{Identical} & \textbf{flipped} & \textbf{Long chains} & \textbf{All chains} \\
\midrule
\grouprow\multicolumn{6}{c}{\textbf{Production engines, fastest configuration}} \\
\otherrow\textbf{vLLM, FP8 cache + n-gram} & \textbf{Workload (26 alone or all 60)} & \textbf{0 / 26} & \badcell{4 / 26} & \textbf{603.4} & \textbf{716.8} \\
\otherrow & \textbf{Server load (13 online runs)} & \textbf{0 / 60} & \badcell{26 / 60} &  &  \\
\otherrow\quad \textbf{on Qwen3-VL-8B} & \textbf{Workload (17 alone or all 60)} & \textbf{0 / 17} & \badcell{2 / 17} & \textbf{432.7} & \textbf{562.4} \\
\otherrow\quad \textbf{on Ministral-3-14B} & \textbf{Workload (21 alone or all 60)} & \textbf{0 / 21} & \badcell{4 / 21} & \textbf{184.8} & \textbf{244.2} \\
\otherrow\quad \textbf{on R1-Distill-Llama-8B$^e$} & \textbf{Workload (24 alone or all 123)} & \textbf{0 / 24} & \badcell{5 / 24} & \textbf{791.2} & \textbf{975.0} \\
\otherrow\textbf{SGLang, n-gram}$^a$ & \textbf{Workload} & \textbf{0 / 26} & \badcell{6 / 26} & \textbf{218.7} & \textbf{242.4} \\
\midrule
\grouprow\multicolumn{6}{c}{Production engines, reproducible modes} \\
\otherrow vLLM batch-invariant, int4 cache + n-gram & Workload & 23 / 26 & 0 / 26 & \badcell{152.2} & \badcell{170.9} \\
\otherrow \quad at most 11 requests at a time & Workload & 26 / 26 & 0 / 26 & \badcell{78.5} & \badcell{75.4} \\
\otherrow SGLang deterministic, bf16 cache & Workload & 6 / 26 & 5 / 26 & \badcell{117.7} & \badcell{146.9} \\
\otherrow \quad at most 3 requests at a time & Workload & 26 / 26 & 0 / 26 & \badcell{73.9} & \badcell{78.2} \\
\otherrow SGLang deterministic, bf16 cache + n-gram & Rerun in the same process & 0 / 3$^b$ & n/a$^b$ & \badcell{15.7} & -- \\
\midrule
\grouprow\multicolumn{6}{c}{Compression methods, authors' code} \\
\otherrow LongFlow {\footnotesize(arXiv'26)} & Batch companions & 0 / 26 & 2 / 26 & \badcell{53$^c$} & -- \\
\otherrow G-KV {\footnotesize(arXiv'25)} & Batch companions & 10 / 26 & 2 / 26 & \badcell{28$^c$} & -- \\
\otherrow R-KV {\footnotesize(\textsc{neurips}'25)} & Rerun, one request at a time & 12 / 12 & 0 / 12 & \badcell{17--18$^c$} & -- \\
\otherrow KIVI-2 {\footnotesize(\textsc{icml}'24)} & Rerun, one request at a time & 6 / 6 & 0 / 6 & \badcell{11$^c$} & -- \\
\midrule
\rowcolor[gray]{0.92}\multicolumn{6}{c}{Eviction with speculative decoding} \\
keys\_values {\footnotesize(Qwen3-8B)} & Speculation on or off & 10 / 16$^d$ & 0 / 16$^d$ & 10--14$^{c,d}$ & -- \\
\sys{} without its eviction rules & Tokens per step and request order & 15 / 60 & 3 / 60 &  &  \\
\oursrow \textbf{\sys{} (ours)}$^f$ & Tokens per step and request order & \goodcell{60 / 60} & \goodcell{0 / 60} & \goodcell{658.6} & \goodcell{806.9} \\
\oursrow & Workload & \goodcell{26 / 26} & \goodcell{0 / 26} & \goodcell{} & \goodcell{} \\
\oursrow & Server load (13 online runs) & \goodcell{60 / 60} & \goodcell{0 / 60} & \goodcell{} & \goodcell{} \\
\oursrow \quad on Qwen3-VL-8B & Workload & \goodcell{17 / 17} & \goodcell{0 / 17} & \goodcell{483.0} & \goodcell{607.2} \\
\oursrow \quad on Ministral-3-14B & Workload & \goodcell{21 / 21} & \goodcell{0 / 21} & \goodcell{243.8} & \goodcell{285.6} \\
\oursrow \quad on R1-Distill-Llama-8B$^e$ & Workload & \goodcell{24 / 24} & \goodcell{0 / 24} & \goodcell{773.2} & \goodcell{1,133.1} \\
\bottomrule
\end{tabular}

\vspace{3pt}
\parbox{0.94\linewidth}{\footnotesize $^a$Outputs are compared under greedy decoding with an FP8 cache; throughput is with the faster bf16 cache. $^b$A probe of 256 tokens, too short for answers. $^c$At the batch size the authors' code allows, which is one request for R-KV, KIVI-2 and keys\_values; with six requests, as in LongFlow and G-KV, \sys{} gives 461--489. $^d$On shorter chains, of 4.7--16.4k tokens. $^e$Shorter chains (mean 24k); 14 evict. $^f$At a preset slot count (\cref{sec:limits}); the 13 loads fill 3.5--18.6 of 24 slots on average. A dash: not measured.}
\end{table*}

\paragraph{Cache compression and speculative decoding.}
On long chains, the two largest speedups are to shrink the cache, by quantization~\citep{kivi,bitdecoding} or eviction~\citep{h2o,snapkv,rkv,longflow,gkv,thinkv,randomattention}, and to verify several tokens per step speculatively~\citep{leviathan2023,chen2023}.

Reproducible stacks now include speculative decoding~\citep{exactonpaper,samepath}, FP8 caches~\citep{milestop,vllmrl}, compression built into the model~\citep{vllm62365} and reversible precision changes~\citep{downshift}, all with a cache state that can be recomputed or undone. None combines speculation with a lossy state that accumulates across steps, where tokens are packed to 4 bits in groups or evicted for good (\cref{sec:related}).

\paragraph{Sources of schedule dependence.}
Over a dense cache, even in FP8, speculative decoding is exact up to reduction order: each position is computed as if decoded alone. A compressed cache ties its state to the schedule in four ways.

4-bit storage alone brings (i)~\emph{quantization timing}: tokens are packed in groups, and positions past a packing boundary in the same step still read the old values. Eviction adds (ii)~\emph{votes of rejected drafts}, already in the scores; (iii)~\emph{bookkeeping by step count}, such as compressing every 128 steps~\citep{rkv}; and (iv)~\emph{refreshes inside a step}. Scheduling adds batch-dependent rounding and recomputation after preemption (\cref{tab:conflicts}).

Batch-invariant numerics are not enough once the tokens per step change, as when speculation is switched off. Without our packing rule, all 20 chains tested diverge long before eviction starts (\cref{fig:ablation}); without the eviction rules, all 45 evicting chains diverge once it does (\cref{fig:problem,sec:two-schedules}).

\paragraph{Schedule invariance as a design principle.}
Reproducibility usually costs speed. \sys{} instead designs the whole system around it: five rules make the state of the compressed cache depend only on the committed tokens (\cref{sec:invariance}), so drafts can be verified against it exactly. 4-bit storage, eviction, speculation and dynamic scheduling then work together, and on long chains under memory pressure the result outruns even vLLM's fastest, non-reproducible mode.

\paragraph{Contributions.}
\begin{enumerate}[leftmargin=*]
\item \sys, an inference system that co-designs cache, eviction, kernel and scheduler for reproducibility (\cref{sec:system}): at a preset slot count, outputs never depend on load.
\item A definition of schedule invariance, a proof that it implies exactness, and sufficient rules for using 4-bit storage, eviction and speculation together (\cref{sec:invariance,sec:abl-exact}): to our knowledge, the first for a stateful, lossy cache.
\item A measurement of how often existing systems change outputs when only the schedule changes (\cref{tab:repro}).
\item An evaluation of the rules by invariance and cost, and of the system by speed and accuracy (\cref{sec:eval-exact,sec:eval-quality,sec:eval-speed,sec:ablation}):
  \begin{itemize}[leftmargin=*,itemsep=3pt]
  \item \textbf{Rules:} all 4,747 comparisons are bit-identical (3,550 evicting); the three for the cache cost 3\% in speed.
  \item \textbf{Speed on long chains:} 1.59--1.68$\times$ our engine with an FP8 cache, also reproducible, and, when memory is short, 1.08--1.32$\times$ vLLM's fastest, non-reproducible mode.
  \item \textbf{Long RL rollouts:} 1.24--1.28$\times$ vLLM's fastest mode, with exactly recomputable log-probabilities.
  \item \textbf{Online serving:} identical outputs at every load; ahead of vLLM's fastest mode only once memory runs short.
  \item \textbf{Quality:} within 1.1 points of a full cache on three models.
  \end{itemize}
\end{enumerate}

\section{Related work}
\label{sec:related}

\paragraph{KV compression and RL rollouts.}
Eviction methods for reasoning models drop tokens during decoding, often periodically~\citep{rkv,longflow,gkv,thinkv}; most are evaluated at 32k tokens or less, none under multi-token decoding. Others evict pages or blocks~\citep{pagedeviction,arkvale}, recall entries from the host~\citep{arkvale,freekv,shadowkv}, or combine quantization~\citep{kivi,bitdecoding} with eviction~\citep{breadthkv}.

In RL, KV4-RL~\citep{kv4rl} quantizes rollout caches to 4 bits and Sparse-RL~\citep{sparserl} evicts, but importance weighting alone does not contain the mismatch with the trainer. Rollouts that match exactly still use full or FP8 caches~\citep{vllmrl,milestop}.

\paragraph{Verifying against a full cache.}
MagicDec~\citep{magicdec}, TriForce~\citep{triforce} and VeriCache~\citep{vericache} draft from a compressed cache, and SparseSpec~\citep{sparsespec} by attending to part of the cache, to reproduce the \emph{uncompressed} model. All four read a full cache at every verification, 4.8~GB per Qwen3-VL-4B row at 32k tokens. A poor draft costs only speed, so their eviction need not be schedule-invariant.

\sys{} keeps no full cache: it verifies against the evicting cache itself, and is exact with respect to the compressed-cache model, whose accuracy we measure in \cref{sec:eval-quality}.

\paragraph{Verifying against less than a full cache.}
Dustin~\citep{dustin} verifies against a part of the full cache and reports negligible accuracy loss, not exactness. QuantSpec~\citep{quantspec} verifies against an INT8 cache with full-precision buffers flushed after verification rounds, an instance of mechanism (i) in \cref{sec:intro}. Downshift~\citep{downshift} changes KV precision under memory pressure but neither evicts nor speculates. To our knowledge, no prior system verifies exactly against a quantized, evicting cache.

\paragraph{Determinism and batch invariance.}
Batch-invariant kernels~\citep{tmblog} and position-keyed randomness~\citep{dice} make dense inference reproducible; multi-token verification also needs fixed shapes~\citep{vegafafnir}. SamePath~\citep{samepath} and ``Exact on Paper''~\citep{exactonpaper} match speculative to non-speculative decoding, on bf16 checkpoints and on uncompressed greedy chains up to 4,096 tokens; \citet{daliri} study draft-invariant couplings.

CoRun~\citep{corun} and BlockLock~\citep{blocklock} instead pad steps to a fixed shape; CoRun admits a request only if its full length fits. We share the fixed shape and add speculation, a lossy evicting cache and bit-exact swaps. vLLM proposes the fixed-size KV splits behind ours~\citep{vllmsplit}. Vosti~\citep{vosti} verifies kernels that recompute lossless KV bit for bit. Compression is covered only when stateless~\citep{deepseekv4,vllm62365}; we add a stateful, lossy cache.

\paragraph{Serving engines.}
vLLM~\citep{vllm} introduced paged KV memory with preemption, now by recomputation; SGLang~\citep{sglang} and others add CUDA graphs and speculative decoding. We adopt these but replace batch-dependent splits and recomputation.

\section{Schedule invariance}
\label{sec:invariance}

\Cref{tab:conflicts} lists where common speedups conflict with reproducibility. The first two groups are specific to a compressed cache; the third is known. Shape means positions per row and slots; the R4 count varies only the former.

\begin{table}[t]
\centering\small
\caption{How combined speedups make outputs depend on the schedule, and how many of the outputs tested change when a conflict is left in place (\cref{fig:ablation}; preemption in SGLang, \cref{app:other-systems}).}
\label{tab:conflicts}
\setlength{\tabcolsep}{2.5pt}
\tabstyle
\begin{tabularx}{\linewidth}{Xlc}
\toprule
\textbf{Conflict} & \ourshead & \textbf{Changed} \\
\midrule
\tabgroup{3}{4-bit storage + speculative decoding} \\
Packing mid-step & Steps cut there (R3) & \badtext{20 / 20} \\
\midrule
\tabgroup{3}{Eviction + speculative decoding} \\
Rejected drafts vote & Commit-only votes (R1) & \badtext{11 / 20} \\
Votes follow steps & Fixed positions (R2) & \badtext{10 / 20} \\
Refreshes follow steps & Fixed positions (R2) & \badtext{18 / 20} \\
Refresh mid-step & Steps cut there (R3) & \badtext{17 / 20} \\
\midrule
\tabgroup{3}{Dynamic scheduling} \\
Rounding follows shape & Fixed shapes (R4) & \badtext{20 / 20} \\
Preempted KV recomputed & Swap and restore & \badtext{5 / 5} \\
\bottomrule
\end{tabularx}
\end{table}

\subsection{Definitions}
Consider one request (a \emph{row}) with key $r$. The key is the request's identity, not its batch slot. Its committed tokens are $x_1, x_2, \dots$ at absolute positions. A decoder with a compressed cache defines
\begin{itemize}
\item a state transition $S_p = T(S_{p-1}, x_p, p)$, and
\item a logit function $\ell_{p+1} = g(S_p, x_{\le p})$, evaluated with a fixed kernel configuration.
\end{itemize}
Evaluating $T$ and $g$ one position at a time defines the \emph{compressed-cache model} $\pC$. It is an ordinary autoregressive model, lossy relative to the full model.

\begin{definition}[Schedule invariance]
\label{def:invariance}
An \emph{execution schedule} $\sigma$ partitions each row's positions into steps of at most $K$ positions and assigns rows to batch slots at each step. An engine is \emph{schedule-invariant} if, for every schedule $\sigma$ and every committed prefix, the state it holds after committing $p$ equals $S_p$, and its logits for $p{+}1$ equal $\ell_{p+1}$ bitwise.
\end{definition}

\paragraph{Scope.}
We fix the per-row step shape (four positions, padded) and the number of slots, which is a setting, not the load: empty slots are padded. Another number can select a dense GEMM kernel with other rounding (\cref{sec:limits}); batch-invariant kernels~\citep{tmblog} could avoid this.

The definition covers pausing, swapping, moving and late admission of rows, which only change which positions are computed in which step.

\subsection{Exactness follows from invariance}
The engine draws the token at position $p$ of row $r$ as $\hat{x}_p = \mathrm{Sample}(\ell_p, u(\mathrm{seed}, r, p))$, where $u$ is a uniform number fixed by the seed, the request key and the absolute position. A draft at $p$ is accepted if and only if it equals $\hat{x}_p$. Otherwise $\hat{x}_p$ is committed as the correction and the step ends.

\begin{proposition}
\label{prop:exact}
If the engine is schedule-invariant, then for any drafter and any schedule, the committed sequence of every row equals the sequence produced by one-token-per-step decoding of $\pC$ with the same random numbers. In particular, greedy outputs are identical, and sampled outputs are distributed exactly as $\pC$.
\end{proposition}
The reason is that neither the logits at $p$ nor the uniform depends on the schedule, so $\hat{x}_p$ is committed at $p$ whether or not a draft matched it. \cref{app:proofs} gives the proof.

\subsection{Rules sufficient for invariance}
The rules let 4-bit storage, eviction and speculation be used together reproducibly, at a small cost (\cref{sec:abl-exact}). 4-bit storage needs R3 even without eviction, because a step that crosses a packing boundary reads values that should already be quantized; eviction also needs R1 and R2. The rules fix when the cache may change, not what it keeps; random eviction works too (\cref{app:policies}). R4 and R5 remove shape-dependent rounding and step- or slot-keyed randomness.
\begin{description}[leftmargin=0pt,itemindent=\labelsep]
\item[R1 Commit-only updates.] A query's votes are applied after verification, and only for committed positions. K/V entries of rejected positions are overwritten by later steps.
\item[R2 Position-anchored transitions.] Positions, never step or batch counters, trigger state transitions: queries vote at absolute positions divisible by 32, and the kept set is refreshed at those divisible by 256. Page means (every 64 tokens) and pool packing (every 128) count from the end of the prompt. New means become visible to votes only at packing boundaries, where R3 cuts.
\item[R3 Boundary-truncated verification.] Drafts are cut at the next packing (128) or refresh (256) boundary, so no step spans a transition that its own positions would read. Within a step, only the step's own K/V are appended, which causal attention sees as in token-by-token decoding.
\item[R4 Position-keyed numerics.] Attention tiles are keyed by absolute position, and the number of splits is fixed or depends only on the row's own pool length (\cref{sec:system}). A position's reduction order thus depends on neither the step size nor the other rows. The dense layers run at a fixed shape: four padded positions per row and a fixed slot count. Quantization scales are per row.
\item[R5 Position-keyed randomness.] Sampling randomness is a function of (seed, request key, absolute position)~\citep{sglangdet,dice}.
\end{description}

\begin{proposition}[proof in \cref{app:proofs}]
\label{prop:rules}
If, at a fixed shape, a kernel's output at a position depends only on the values it reads, not on its slot, offset in the step or neighbors, R1--R5 imply schedule invariance within the scope above.
\end{proposition}

\paragraph{Which rules are new.}
We found no precedent for R1--R3. Under them, packing and score-based eviction depend, like a sliding window, only on positions and committed content. R4 and R5 combine known techniques: fixed shapes~\citep{corun,blocklock}, fixed-size splits~\citep{vllmsplit} and keyed randomness~\citep{sglangdet,llm42,dice}.

\section{\sys}
\label{sec:system}

\begin{figure*}[t]
\centering
\includegraphics[width=\linewidth]{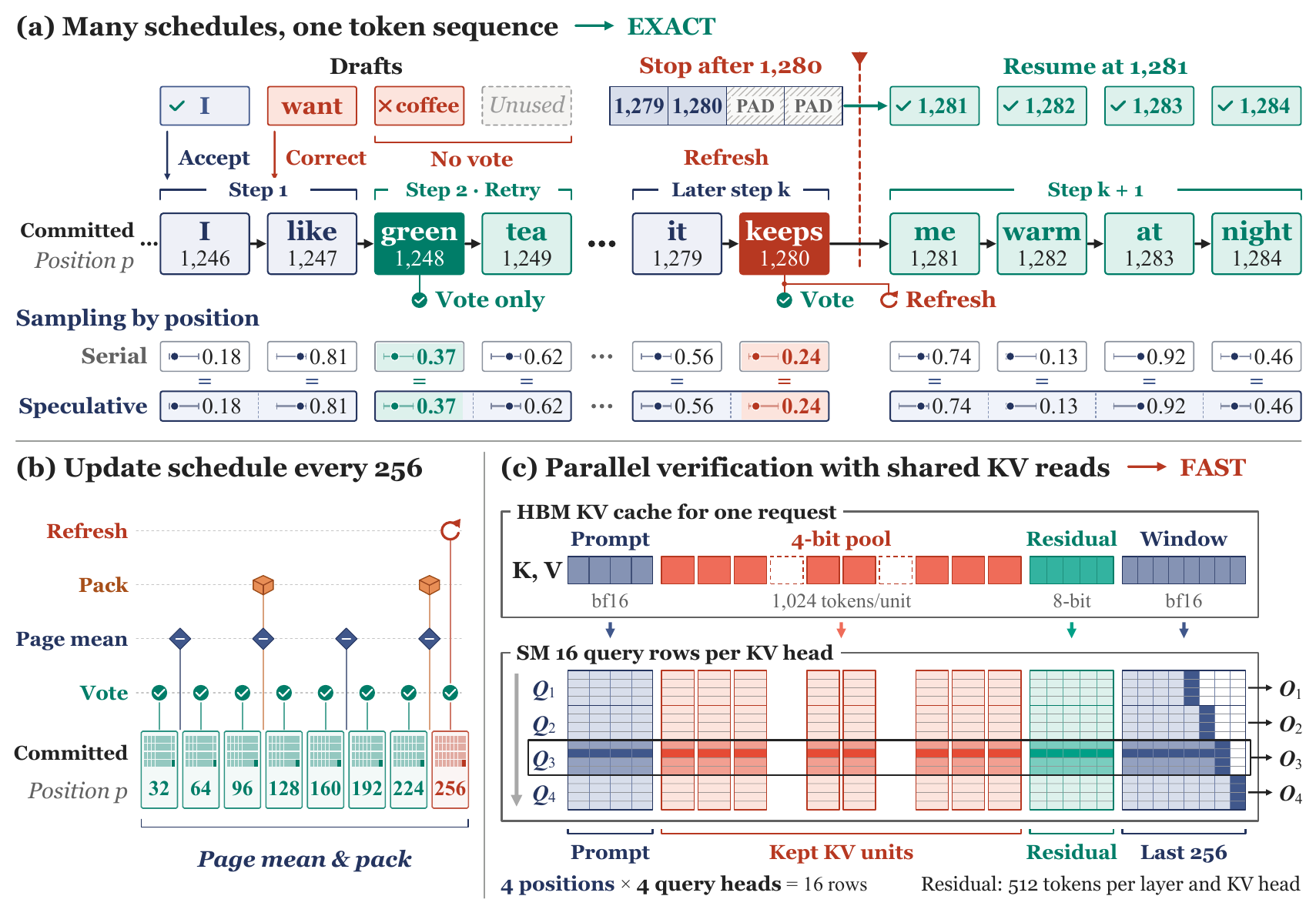}
\caption{Overview of \sys. (a) Commit-only votes, steps cut at boundaries, a fixed padded shape and position-keyed random numbers (R1, R3--R5) make every schedule commit the same tokens. (b) State changes at fixed positions (R2). (c) A fused kernel verifies four positions per KV read over a 4-bit evicting cache and skips evicted units (dashed).}
\label{fig:overview}
\end{figure*}

\sys{} has two layers (\cref{fig:overview}): a compressed cache with schedule-invariant eviction (\cref{sec:cache}), and a serving engine whose scheduling and kernels keep invariance while recovering the efficiency of a production engine (\cref{sec:engine}).

\subsection{Cache and eviction}
\label{sec:cache}

\paragraph{Layout per row.}
\begin{itemize}
\item \textbf{bf16 segments:} the prompt, and a window of the most recent 256 tokens.
\item \textbf{4-bit pool:} older tokens. Keys are quantized per channel in groups of 128 tokens, values per token.
\item \textbf{Units and kept set:} the pool is organized into units of 1,024 tokens. A kept set of $k = \max(16, \lceil f\,m \rceil)$ of the $m$ units is shared by all layers and heads (default $f = 0.8$).
\item \textbf{Residual:} from units outside the kept set, 512 tokens per layer and KV head are retained at 8 bits. They are chosen at each refresh by the refreshing query.
\item \textbf{Page means:} formed every 64 tokens, and used for voting.
\end{itemize}

\paragraph{Eviction.}
Queries at absolute positions that are multiples of 32 vote for units, using page means. The votes are computed inside the attention kernel, and only accepted positions count (R1). Every 256 positions (R2), accumulated votes re-select the kept set; units that leave never return.

Because the kept set never falls below 16 units, short chains are not evicted at all. On long chains, most of the memory saving comes from 4-bit storage (\cref{sec:abl-cache}).

\paragraph{Why these choices.}
Sharing one kept set across layers and heads makes the state small and its transitions cheap to anchor. Coarse units make refreshes rare events that a step can be truncated at (R3) with negligible cost. Votes cast in the kernel add no extra pass over the cache.

\paragraph{Attention kernel.}
One launch per layer computes attention for 16 query rows per KV head (four query heads $\times$ four positions) over the bf16 segments, the kept 4-bit units and the residual, using tensor-core MMAs. Tiles are keyed by absolute position, and votes are emitted in the same pass.

Work along the sequence is split into segments that are combined in segment order. The number of segments of a row is $\min(16, \lceil \text{pool length}/4096 \rceil)$, a function of the row's own length, so it satisfies R4 (\cref{sec:engine}).

\paragraph{Drafting.}
Each row drafts up to three tokens from its own prompt and output, \textbf{with no draft model}. Our default rule is a longest-suffix match (up to 32 tokens). For comparisons with vLLM we also implement vLLM's n-gram rule (lookup length 2--4, three drafts). The drafter only affects speed: outputs are identical under either rule (\cref{sec:eval-exact}).

\subsection{Serving engine}
\label{sec:engine}

The engine batches continuously, pages its cache and replays each step as a CUDA graph, as production engines do, under one constraint: every part must keep the invariance tests of \cref{sec:eval-exact} bit-identical. \Cref{sec:abl-rowlocal} ablates its kernel scheduling and slot count.

\paragraph{Admission and batching.}
Each request is prefilled on its own, as in CoRun~\citep{corun}. Its first 512 generated tokens are decoded inside the batched multi-position step, with full-precision K/V. Batching is continuous: the engine runs a fixed number $B$ of slots, pads empty slots, and refills a slot the moment its row finishes. Because the slot count is fixed, the dense shape is fixed (R4).

\paragraph{Paging and preemption without recomputation.}
The 4-bit pool is shared by all rows in pages of 1,024 tokens, and evicted units return their pages. When pages run short, the engine moves the newest rows' pages to host memory and resumes those rows, oldest first, once enough pages are free; no row is recomputed through prefill, which could change which entries are kept. Once swapped data reaches a per-process cap, rows are paused in place instead.

Neither changes any output, because a row's output depends only on that row (\cref{prop:rules}); \cref{sec:eval-exact} tests both.

\paragraph{CUDA graphs, sampling and fused layers.}
Every decoding step has the same shape ($B \times 4$ positions), so we record it once as a CUDA graph, including our attention kernel and the sampler, and replay it with one launch per step. Refresh, packing and row changes run outside the graph, when needed.

The host computes the keyed uniforms (R5) and checks drafts against the sampled tokens. Top-$p$ needs only the top-$k$ candidates, not a sorted vocabulary, with an exact fallback if ties at the $k$-th value extend past the 64 largest logits. Decoder layers merge the QKV and gate/up projections and fuse normalization, rotary embedding and activation.

\paragraph{Per-row splits and idle rows.}
With few long rows left, a fixed split count starves the GPU: most thread blocks in a launch have no work. Production engines size splits by the number of running requests, which violates R4; ours uses the row's own pool length, like the fixed-size splits proposed for vLLM~\citep{vllmsplit}.

Finished, paused or swapped rows skip attention; a two-stage prefetch overlaps pool loads with computation; and the kernel looks up the page table once per page, not once per tile. Together these keep the GPU busy as rows finish (\cref{sec:abl-rowlocal}).

\section{Evaluation: exactness}
\label{sec:eval-exact}

\paragraph{Setup.}
\begin{itemize}
\item \textbf{Models:} six models of four families: Qwen3-VL-2B/4B/8B-Thinking and Ministral-3-14B-Reasoning (text only; native context 256k), Qwen3-8B (40,960), and DeepSeek-R1-Distill-Llama-8B (128k).
\item \textbf{Data:} AIME 2024 and 2025, 60 problems. For Qwen3-VL-4B, 26 problems have full-KV chains of at least 32,000 tokens (``long26''). Some checks also use the 63-problem second set of \cref{sec:eval-quality}, and the 2B model runs the RL rollouts of \cref{sec:rl}.
\item \textbf{Engine:} $f = 0.8$; up to four positions per row per step, padded; fixed slot count.
\item \textbf{Sampling:} temperature 1.0 (Qwen3-VL, Ministral) or 0.6 (8B text models), top-$k$ 20, top-$p$ 0.95; the 2B rollouts sample the full vocabulary. Randomness is keyed by (seed, request, position).
\item \textbf{What we compare:} for each chain, the generated tokens; the kept set and residual after every refresh; and a 64-bit hash of the logits every 32 positions.
\end{itemize}
Eviction starts at about 17.7k generated tokens; we report how many chains evict.

\begin{table}[t]
\centering\small
\caption{Number of chains whose output changes when the same request is served under a different schedule, with the seed and the slot count fixed. We test Qwen3-VL-Thinking (2B, 4B, 8B), Ministral-3-14B, Qwen3-8B (Q8B) and R1-Distill-Llama-8B (L8B).}
\label{tab:invariance}
\setlength{\tabcolsep}{2pt}
\tabstyle
\begin{tabularx}{\linewidth}{l>{\raggedright\arraybackslash}Xccc}
\toprule
\textbf{Change} & \textbf{Models} & \textbf{Chains} & \textbf{Evicting} & \textbf{Changed} \\
\midrule
\tabgroup{5}{\sys, controlled tests} \\
Companions & 4B, 8B, 2B & 18 & 18 & \goodcell{0} \\
Tokens per step & 4B, 8B, 2B & 23 & 23 & \goodcell{0} \\
Move + pause & 4B & 2 & 2 & \goodcell{0} \\
Late admission & 4B & 2 & 2 & \goodcell{0} \\
Forced swaps & 4B & 2 & 2 & \goodcell{0} \\
\midrule
\tabgroup{5}{\sys, full serving runs} \\
Tokens per step & all but 2B & 423 & 205 & \goodcell{0} \\
Order + slots & Q8B, L8B & 120 & 46 & \goodcell{0} \\
Workload, load & 4B, 8B, 14B, L8B & 808 & 618 & \goodcell{0} \\
Memory budget & 2B, 4B, 8B, L8B & 1,330 & 1,039 & \goodcell{0} \\
Drafter & 4B, Q8B, 2B & 721 & 546 & \goodcell{0} \\
GPU & 4B, 8B, Q8B & 266 & 172 & \goodcell{0} \\
Rescoring & 2B & 1,032 & 877 & \goodcell{0} \\
\midrule
\oursrow\textbf{Total} & & \textbf{4,747} & \textbf{3,550} & \goodcell{0} \\
\bottomrule
\end{tabularx}
\end{table}

\subsection{Invariance}
Each request runs under two schedules, same seed. Under every change in \cref{tab:invariance}, \sys's outputs are bit-identical, even on all 3,550 evicting chains; controlled tests also match kept sets, residuals and logit hashes. Rescoring feeds the sampled tokens back through the engine under another schedule and compares 28M log-probabilities.

Neither more swaps under a smaller memory budget (26 instead of 15 on Qwen3-VL-8B) nor more active requests (3.5--18.6 on average in the 13 online runs) change an output; only the slot count must stay fixed (\cref{sec:limits}). Full runs cover over 85M tokens (\cref{app:invariance}).

\subsection{Consequences of violating the rules}
\label{sec:two-schedules}
\paragraph{Same request, two schedules.}
We serve all 60 AIME problems twice with the same seeds: at up to four tokens per step, then at one, with the request order and the slots reversed. \sys's outputs are identical on all five models.

With our eviction rules off (R1, R2 and R3's refresh cut), 182 of the 186 chains that evict diverge, nearly all as eviction starts, and 14 of the 363 answers flip (\cref{app:invariance}).

\paragraph{A third-party implementation.}
In the unmodified keys\_values library, which documents this limitation~\citep{keysvalues}, speculation over a cache that keeps only the latest 256 tokens diverges from token-by-token decoding on all 8 prompts we tried, and on none without eviction. With 4,096 slots, 6 of 16 longer chains diverge (\cref{tab:repro,app:invariance}).

\section{Evaluation: quality}
\label{sec:eval-quality}

Exactness (\cref{sec:eval-exact}) is relative to the compressed-cache model. Here we ask how close that model is to the full model, and to other compression methods.

\subsection{Against a full cache}
\paragraph{Protocol.}
We evaluate four settings, each capped at 65,536 tokens:
\begin{itemize}
\item Qwen3-VL-4B on AIME 2024/25 (60 problems);
\item Qwen3-VL-4B on a second set of 63 problems, AIME 2026 (30) and HMMT February 2026 (33), both released after the model;
\item Qwen3-VL-8B-Thinking on AIME 2024/25;
\item Ministral-3-14B on AIME 2024/25.
\end{itemize}
The reference is vLLM with a bf16 full cache and the same sampling parameters; for Ministral-3-14B it uses an FP8 cache and n-gram drafts, because a full-length bf16 chain does not fit beside its weights. We report accuracy averaged over seeds (avg@$k$): seven seeds, except four for the 8B model, the same seeds for both systems.

HMMT answers are graded by symbolic equivalence, with the same grader for both systems, and every problem where only one system's answer is graded correct was checked by hand (\cref{app:grading}).

\begin{table}[t]
\centering\small
\caption{Accuracy against a bf16 full cache in vLLM (FP8 for Ministral-3-14B), averaged over seeds. The difference is \sys{} ($f = 0.8$) minus the full cache, in points.}
\label{tab:quality}
\setlength{\tabcolsep}{2pt}
\tabstyle
\begin{tabularx}{\linewidth}{lCccc}
\toprule
 & & \multicolumn{2}{c}{\textbf{Accuracy (\%)$\,\uparrow$}} & \\
\cmidrule(lr){3-4}
\textbf{Model} & \textbf{Seeds} & \ourshead & \textbf{Full cache} & \textbf{Difference} \\
\midrule
\tabgroup{5}{AIME 2024/25 (60 problems)} \\
Qwen3-VL-4B & 7 & \ourscell{73.8} & 74.5 & $-0.7$ \\
Qwen3-VL-8B & 4 & \ourscell{80.4} & 80.8 & $-0.4$ \\
Ministral-3-14B & 7 & \ourscell{83.6} & 84.3 & $-0.7$ \\
\midrule
\tabgroup{5}{AIME 2026 + HMMT February 2026 (63 problems)} \\
Qwen3-VL-4B & 7 & \ourscell{57.4} & 56.2 & $+1.1$ \\
\bottomrule
\end{tabularx}
\end{table}

\paragraph{Results (\cref{tab:quality}).}
\sys{} is within 1.1 points of the full cache in every setting, less than either system varies between seeds (on 4B AIME, 41--47 and 42--47 problems).

\paragraph{Where the difference comes from.}
We also ran the same engine on AIME at $f \in \{0.7, 0.9, 1.0\}$ on 4B (five seeds, \cref{tab:abl-cache}b) and at $f = 1.0$ on 8B and 14B (all seeds).
\begin{itemize}
\item \textbf{4B, curve over $f$:} every $f$ from 0.7 to 1.0 is within 1.3 points of the full cache, and accuracy does not fall as $f$ shrinks.
\item \textbf{Separating the two effects:} 4-bit storage without eviction ($f = 1.0$ against the full cache) changes accuracy by $-0.3$ points on 4B, $-0.4$ on 8B and $-1.2$ on 14B; eviction itself ($f = 0.8$ against $f = 1.0$) by $-0.3$, $0.0$ and $+0.5$.
\end{itemize}

\paragraph{The longest chains.}
On the problems whose full-cache chains average at least 32,768 tokens, \sys{} solves 265 of 657 attempts and the full cache 269. The settings differ in sign: $-1.6$ points on 4B AIME (82 against 85 of 182), $+2.3$ on the second 4B set (81 against 75 of 266), $-5.3$ on 8B AIME (30 against 34 of 76) and $-2.3$ on 14B AIME (72 against 75 of 133). The 8B and 14B gaps do not come from eviction: $f = 1.0$ solves 29 and 72.

\paragraph{Lengths and truncation.}
Mean chain lengths differ by at most 1.2k tokens in every group. Truncation varies by setting: \sys{} truncates more chains on 14B (35 against 26; 40 without eviction) and with seeds 5 and 6 on the 4B sets (26 against 21 per seed), and fewer with seeds 0--4 on the second set (67 against 77).

\paragraph{Fidelity to a full cache.}
We force the same tokens through the engine on six long chains per window and compare its predictions with those of an exact full cache.

The mean KL divergence is 0.0013~nats before eviction (positions 9,000--10,535), 0.0026 after it (24,000--25,535) and 0.0036 much later (48,000--49,535); the most likely token differs at 1.1\%, 1.5\% and 1.4\% of positions. In the last two windows, 4-bit storage without eviction gives 0.0014 and 0.0017 (\cref{tab:abl-cache}b).

\begin{figure*}[t]
\centering
\includegraphics[width=\linewidth]{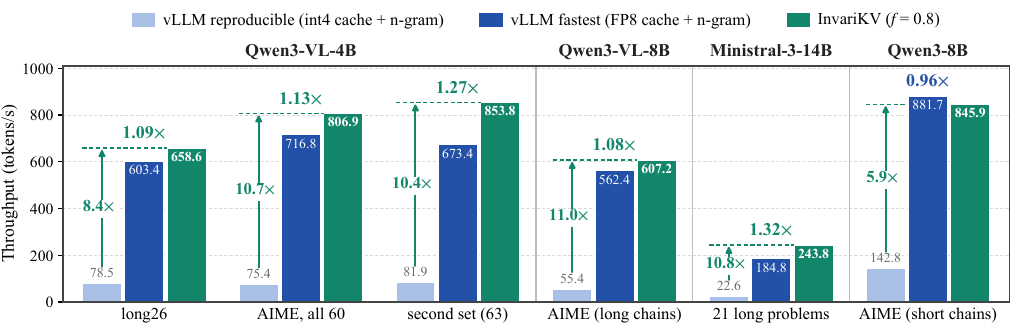}
\caption{End-to-end throughput on one A100-40GB at equal memory. Ratios: speedup of \sys{} over the bar below. \Cref{tab:e2e-arms} gives other configurations.}
\label{fig:e2e}
\end{figure*}

\subsection{Against compression baselines}
Qwen3-8B, 60 AIME problems, seed 0, cap 40,960. All baselines run their authors' code; we change only configuration and wiring.

\Cref{tab:baselines} reports each eviction method at its recommended budget and at a budget giving the same memory as ours, and adds the long-chain runs below. KIVI-2, a quantization-only method, runs at its authors' defaults; it keeps 0.19 of the bf16 cache per row, against 0.22 for \sys{} on chains of 32k tokens or more.

\paragraph{Results (\cref{tab:baselines}).}
\begin{itemize}
\item \textbf{At recommended budgets,} the eviction baselines fall 27--57 points below \sys, mostly because their chains run to the cap.
\item \textbf{At equal memory,} all four baselines are within 5 points, though the eviction baselines truncate more chains.
\item \textbf{Wiring check.} With a budget larger than any chain, they agree with our $f = 1.0$ on whether a problem is solved in 16 of 17 runs (\cref{app:longflow,app:details}).
\end{itemize}
\paragraph{Long chains.}
The Qwen3-8B chains are short, so we also run the 26 long problems with Qwen3-VL-4B, at our memory where the baseline's code allows; R-KV's fits only 65\% of it. R-KV and KIVI-2 finished only part of the set, in an order independent of the outcome (\cref{app:details}).

The eviction baselines fall behind mainly because their chains do not finish; KIVI-2, which drops no tokens, cannot be told apart from \sys{} on 13 problems. We claim parity in accuracy, with exact multi-token decoding, which no baseline provides.

\section{Evaluation: efficiency}
\label{sec:eval-speed}

\subsection{End to end against vLLM}
\paragraph{Protocol.}
We compare full generations, from prompt to EOS, with the vLLM~0.32.0 release~\citep{vllm} (engine arguments in \cref{app:details}), under one protocol:
\begin{itemize}
\item \textbf{Hardware:} one A100-PCIe-40GB per run, with the same four logical CPU cores.
\item \textbf{Workload:} all requests are submitted at $t = 0$. Seed 0 and the models' default sampling parameters. The cap is 65,536 generated tokens, or 40,960 in total for Qwen3-8B.
\item \textbf{Problem sets:}
  \begin{itemize}
  \item Qwen3-VL-4B: all 60 AIME 2024/25 problems, the 26 long ones (long26), and the 63-problem second set of \cref{sec:eval-quality}.
  \item Qwen3-VL-8B (chains of 29k tokens on average): AIME 2024/25.
  \item Ministral-3-14B: the 21 AIME 2024/25 problems that reach 32,000 tokens in a separate vLLM run.
  \item Qwen3-8B (short chains, median 14k): AIME 2024/25.
  \end{itemize}
\item \textbf{Memory:} vLLM runs at \texttt{gpu\_memory\_utilization} 0.90. We size our page pool to the peak of its fastest arm, 36--37~GiB on \texttt{nvidia-smi}. Our other runs use up to 1.5~GiB more, which changes 4B speeds by under 0.5\%.
\item \textbf{Drafting:} the main comparison uses the same draft rule in both systems, vLLM's n-gram lookup with three drafts, taken after the latest match. Our other runs, including the ablations except \cref{tab:abl-cache}, take the earliest match, as vLLM 0.19.1 did; this makes \sys{} 4--9\% slower and changes no output.
\item \textbf{Metric:} generated tokens divided by wall time from submission to the last finished request. Prefill is included; model loading and graph capture are not. The two systems' total lengths differ by 3--8\%.
\end{itemize}
\textbf{Concurrency.} Each system runs each set at the fastest setting we tried.
\begin{itemize}
\item For vLLM we try its default limit on running requests and two or three lower ones per set (\cref{app:e2e-arms}).
\item For Qwen3-VL-4B we use 24 slots on every set, so the workloads of \cref{tab:repro} share one shape. For the other models we use the best of three slot counts: 20 on Qwen3-VL-8B, 8 on Ministral-3-14B and 24 on Qwen3-8B.
\end{itemize}

\paragraph{Results (\cref{fig:e2e}).}
\begin{itemize}
\item \textbf{Against the reproducible mode,} \sys{} is 8.4--11.0$\times$ faster. Most of the gap is vLLM's own: on long26, its slow int4 kernel accounts for 3.7$\times$, the mode with its limit on requests for 2.1$\times$, and our lead over its fastest mode for 1.09$\times$. We give this batch-invariant mode an int4 cache, the faster of its two, and only as many requests (3--12) as fit at full length: preempted ones may change, even with CPU offload (\cref{app:other-systems}).
\item \textbf{Against CoRun-style serving}~\citep{corun}, which admits only requests that fit at full length, \sys{} is 2.3--2.6$\times$ faster. We found no public code, so we time vLLM's fastest mode, though not reproducible, with no drafts and the five requests that fit; our own engine run that way is reproducible but slower (\cref{app:e2e-arms}).
\item \textbf{Against the fastest mode,} which is not reproducible, the gain comes from the cache: with the same FP8 cache and draft rule, our engine, still reproducible, runs at 0.67--0.69$\times$ vLLM's speed, and the 4-bit evicting cache makes it 1.59--1.68$\times$ faster (\cref{tab:e2e-arms}).
\item \textbf{When it helps.} The gain needs long chains and memory pressure. On Qwen3-8B only 7 of 60 chains exceed 32k tokens; on R1-Distill-Llama-8B it is 1.16$\times$ with 123 problems queued but 0.98$\times$ on 24 that fit at once (\cref{tab:repro}). It peaks on Ministral-3-14B, whose weights leave the least room: 1.32$\times$ on 21 long problems, 1.17$\times$ on all 60.
\end{itemize}
\suppressfloats[t]
\begin{table}[t]
\centering\small
\caption{Compression baselines, run with their authors' code. Truncated chains are cut off at the token cap. vLLM uses n-gram drafts. Below R-KV and KIVI-2, \sys{} is scored on the same problems.}
\label{tab:baselines}
\setlength{\tabcolsep}{3pt}
\tabstyle
\begin{tabularx}{\linewidth}{lcCc}
\toprule
\textbf{Method} & \textbf{KV budget} & \textbf{Solved$\,\uparrow$} & \textbf{Truncated$\,\downarrow$} \\
\midrule
\tabgroup{4}{Qwen3-8B, AIME 2024/25 (60 problems, cap 40,960)} \\
vLLM, full cache & FP8 & 44 / 60 & 2 \\
\midrule
LongFlow {\footnotesize(arXiv'26)} & 3,200 & 26 / 60 & 20 \\
\quad at equal memory & 10,272 & 39 / 60 & 5 \\
G-KV {\footnotesize(arXiv'25)} & 2,048 & 8 / 60 & 49 \\
\quad at equal memory & 10,075 & 40 / 60 & 12 \\
R-KV {\footnotesize(\textsc{neurips}'25)} & 1,536 & 10 / 60 & 46 \\
\quad at equal memory & 10,131 & 40 / 60 & 8 \\
KIVI-2 {\footnotesize(\textsc{icml}'24)} & 2-bit & 40 / 60 & 4 \\
\oursrow\textbf{\sys{} (ours)} & 4-bit, $f = 0.8$ & \textbf{42 / 60} & \textbf{2} \\
\midrule
\tabgroup{4}{Qwen3-VL-4B, long AIME problems (cap 65,536)} \\
LongFlow {\footnotesize(arXiv'26)} & 15,632 & 4 / 26 & 17 \\
G-KV {\footnotesize(arXiv'25)} & 15,436 & 4 / 26 & 21 \\
\oursrow\textbf{\sys{} (ours)} & 4-bit, $f = 0.8$ & \textbf{7 / 26} & \textbf{11} \\
\midrule
R-KV {\footnotesize(\textsc{neurips}'25)} & 10,131 & 1 / 24 & 23 \\
\oursrow\textbf{\sys{} (ours)} & 4-bit, $f = 0.8$ & \textbf{7 / 24} & \textbf{10} \\
\midrule
KIVI-2 {\footnotesize(\textsc{icml}'24)} & 2-bit & 2 / 13 & 5 \\
\oursrow\textbf{\sys{} (ours)} & 4-bit, $f = 0.8$ & \textbf{3 / 13} & 5 \\
\bottomrule
\end{tabularx}
\end{table}

\paragraph{Where the long-chain gain comes from in time.}
In the first ten minutes of long26, when chains are short, \sys{} generates 1,116~tok/s against 850 for vLLM's fastest mode, and in the next ten, with many long rows, 698 against 541. It then has few rows left and slows to 484 and 180~tok/s, while vLLM, with requests still to admit, continues at 622 and 370; \cref{sec:abl-rowlocal} ablates this tail, and \cref{app:latency} gives latencies.

\paragraph{Online serving.}
\label{sec:online}
We also serve the 60 AIME problems with Qwen3-VL-4B under Poisson arrivals, at 0.48--2.90 requests per minute on one trace and 1.16--1.93 on a second, against vLLM's fastest mode (\cref{app:online}).

At low rates vLLM is faster: few rows run at once, so a smaller cache saves little and vLLM's faster engine decides. Up to 1.16 requests per minute on the first trace, its median time per output token (TPOT) is 10--32\% lower. As memory runs short, vLLM starts to preempt, and \sys{} overtakes it in throughput and median completion time, between 1.16 and 1.69 requests per minute depending on the trace. At 1.93 it leads on every metric on both traces, with 1.14$\times$ the throughput and 1.32--1.37$\times$ faster median completion. At 2.90 these gains reach 1.24$\times$ and 1.54$\times$, but our 24 slots fill up: the p90 time to first token is 474~s against 86~s.

With all requests at once, vLLM preempts 110 times and recomputes each dropped cache through prefill; its TPOT p99 is 208 against our 37~ms. \sys{} swaps rows out 16 times and resumes them from the same bits. Its 60 outputs are bit-identical in all 13 runs; none of vLLM's is (\cref{tab:repro}).

\subsection{RL rollouts}
\label{sec:rl}
Reproducible rollouts are one of the uses that motivate reproducible inference (\cref{sec:intro}). We sample one GRPO-sized batch~\citep{deepseekmath}, 64 problems $\times$ 8 samples at temperature 1 with a 32,768-token cap, from Qwen3-VL-2B-Thinking (text only), on DAPO-Math~\citep{dapo} and on 64 AIME/HMMT problems. We then recompute every sampled token's log-probability with a teacher-forced pass, as an RL trainer does (\cref{tab:rl}).

\begin{table}[t]
\centering\small
\caption{RL rollouts with Qwen3-VL-2B-Thinking, 512 samples per set, one seed. Speedup: time to finish the batch, over vLLM's fastest mode (FP8 cache and n-gram speculation). $k_3$: mismatch with the trainer, $10^{-3}$. Correct: of 512.}
\label{tab:rl}
\setlength{\tabcolsep}{3pt}
\tabstyle
\begin{tabularx}{\linewidth}{lCCC}
\toprule
\textbf{Sampler} & \textbf{Speedup$\,\uparrow$} & $\boldsymbol{k_3}\,\downarrow$ & \textbf{Correct$\,\uparrow$} \\
\midrule
\tabgroup{4}{DAPO-Math} \\
vLLM, fastest mode & 1.00$\times$ & 7.68 & 289 \\
\oursrow\textbf{\sys{} (ours)} & \goodcell{1.24$\boldsymbol{\times}$} & \textbf{1.86} & 282 \\
\midrule
\tabgroup{4}{AIME/HMMT} \\
vLLM, fastest mode & 1.00$\times$ & 7.95 & 85 \\
\oursrow\textbf{\sys{} (ours)} & \goodcell{1.28$\boldsymbol{\times}$} & \textbf{2.03} & 90 \\
\bottomrule
\end{tabularx}
\end{table}

\begin{itemize}
\item \textbf{Speed.} The gain comes although only a third of the DAPO tokens and 43\% of the AIME/HMMT tokens follow the start of eviction.
\item \textbf{Exact recomputation.} The same configuration reproduces all 28.3M log-probabilities bit for bit; naive eviction cannot (\cref{sec:abl-exact}).
\item \textbf{Mismatch with the trainer.} $k_3 = \mathbb{E}[e^{r} - 1 - r]$, where $r = \log\pi_{\text{trainer}} - \log\pi_{\text{sampler}}$ and the trainer is a bf16 forward pass. Ours is about a quarter of that of vLLM's FP8 cache (a bf16 cache gives 0.58 and 0.60); on DAPO it rises once eviction starts, then stays level.
\end{itemize}

\paragraph{Trainer side and shorter chains.}
With verl~\citep{hybridflow} (FSDP, Qwen3-1.7B), the same update from the same batch gives different parameters in two runs under the default configuration. With its deterministic settings, two runs give bit-identical parameters, optimizer state and updated log-probabilities after a full update on 2 and 4 GPUs, at 6--24\% more update time. Together with exact rollouts, this makes a whole RL run repeatable in principle; we leave that end-to-end run to future work.

Qwen3-1.7B's DAPO chains are shorter (11.8k tokens on average over five seeds), so eviction covers only 12\% of their tokens and saves little. vLLM is faster there: \sys{} reaches 0.87$\times$ the speed of its fastest mode with 64 slots, and 0.83$\times$ with 48.

The slot count is part of a run's configuration: samplers with 48 and with 12 slots produce different chains.

\section{Ablation study}
\label{sec:ablation}

We ablate the four parts of \sys. The rules keep decoding exact (\cref{sec:abl-exact}). The compressed cache reduces the bytes each step reads (\cref{sec:abl-cache}). The multi-position kernel verifies several positions with each read (\cref{sec:abl-kernel}). Row-local execution keeps the GPU busy as rows finish (\cref{sec:abl-rowlocal}).

\subsection{Rules for exactness}
\label{sec:abl-exact}

\begin{figure}[t]
\centering
\includegraphics[width=\linewidth]{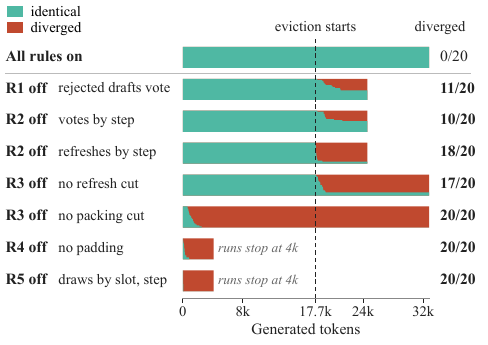}
\caption{Switching off one rule at a time. Each band shows the share of 20 chains whose outputs with four and with one token per step are still identical (same companions; greedy, except R5), up to where the runs stop.}
\label{fig:ablation}
\end{figure}

\paragraph{Cost of the rules.}
R1--R3 lower throughput by 3\%, from 650 to 631~tokens/s on the same long26 chains, without CUDA graphs (\cref{app:invariance}). Votes are computed in the attention kernel's own pass (\cref{sec:abl-kernel}). R3 shortens at most one step every 128 positions, so accepted tokens per row step drop by only 0.6\%. R4's fixed shape wastes computation when a row has fewer than three drafts, but a CUDA graph needs it anyway.

\paragraph{Every rule is needed.}
\Cref{fig:ablation} switches off one rule at a time and compares up to four tokens per step with one, on 20 long26 problems (Qwen3-VL-4B, $f = 0.8$).

With all rules on, every chain is identical. With any one part off, at least half diverge: once eviction starts for R1, R2 and the refresh cut of R3, and within the first 2.6k tokens for the others (\cref{app:invariance}). So 4-bit storage needs R3 even without eviction.

\begin{table}[t]
\centering\small
\caption{Naive eviction against \sys{} in RL rollouts (DAPO-Math; setup, $k_3$ and speedup as in \cref{tab:rl}, but both with the earlier draft rule). Exact: sampled log-probabilities that recomputation reproduces bit for bit. $^e$Without CUDA graphs.}
\label{tab:abl-rl}
\setlength{\tabcolsep}{3pt}
\tabstyle
\begin{tabularx}{\linewidth}{lCccC}
\toprule
 & & \textbf{Max error} & & \\
\textbf{Sampler} & \textbf{Exact$\,\uparrow$} & \textbf{(nats)$\,\downarrow$} & $\boldsymbol{k_3}\,\downarrow$ & \textbf{Speedup$\,\uparrow$} \\
\midrule
Naive eviction & 73.8\% & 14.1 & 1.94 & 1.17$\times^e$ \\
\oursrow\textbf{\sys} & \goodcell{100\%} & \goodcell{0} & 1.86 & 1.17$\times$ \\
\bottomrule
\end{tabularx}
\end{table}

\paragraph{What invariance changes downstream.}
In RL rollouts (\cref{tab:abl-rl}), the eviction rules leave the mismatch with the trainer and the speed about where they are. Nor does a trainer need them if it records log-probabilities while sampling. What they buy is a rollout that can be audited and repeated: without them, recomputation misses about a quarter of the sampled log-probabilities.

\subsection{Compressed cache}
\label{sec:abl-cache}

\begin{table}[!t]
\centering\small
\caption{The compressed cache, on Qwen3-VL-4B. (a) Cache formats at equal memory, on long26. (b) Kept fraction $f$: accuracy on 60 AIME problems over five seeds (bf16 full cache: 73.7), KL to a full cache from tokens 24,000 and 48,000 ($10^{-3}$~nats), memory at 64k relative to bf16, and speed on long26. \sys's speed: mean of two runs.}
\label{tab:abl-cache}
\setlength{\tabcolsep}{3pt}
\tabstyle
\begin{tabularx}{\linewidth}{lCcc}
\multicolumn{4}{l}{\textbf{(a) Cache format}} \\
\toprule
\textbf{Cache} & \textbf{Slots} & \textbf{Tokens/s$\,\uparrow$} & \textbf{Speedup$\,\uparrow$} \\
\midrule
bf16, full & 8 & 286.6 & 1.00$\times$ \\
FP8, full & 16 & 413.6 & 1.44$\times$ \\
4-bit, no eviction ($f = 1.0$) & 24 & 605.9 & 2.11$\times$ \\
\oursrow\textbf{4-bit + eviction ($\boldsymbol{f = 0.8}$)} & 24 & \goodcell{658.7} & \goodcell{2.30$\boldsymbol{\times}$} \\
\bottomrule
\end{tabularx}

\vspace{8pt}
\begin{tabularx}{\linewidth}{lcCCcc}
\multicolumn{6}{l}{\textbf{(b) Kept fraction}} \\
\toprule
 & & \multicolumn{2}{c}{\textbf{KL$\,\downarrow$}} & & \\
\cmidrule(lr){3-4}
$\boldsymbol{f}$ & \textbf{Accuracy$\,\uparrow$} & \textbf{24k} & \textbf{48k} & \textbf{Memory$\,\downarrow$} & \textbf{Tokens/s$\,\uparrow$} \\
\midrule
1.0 & 73.3 & 1.4 & 1.7 & 0.286 & 605.9 \\
0.9 & 72.7 & 1.7 & 2.2 & 0.261 & 617.5 \\
\oursrow\textbf{0.8} & 73.0 & 2.6 & 3.6 & 0.236 & 658.7 \\
0.7 & 75.0 & 5.5 & 4.9 & 0.211 & 751.7 \\
\bottomrule
\end{tabularx}
\end{table}

\begin{figure*}[t]
\centering
\includegraphics[width=\linewidth]{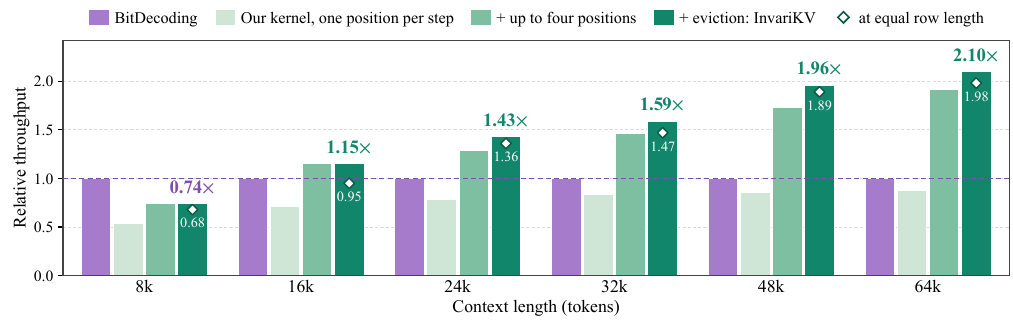}
\caption{Steady-state decoding throughput relative to BitDecoding (4-bit, group 128), adding one design point per bar. Diamonds: \sys{} at equal row length. Below about 17.7k tokens, $f = 0.8$ evicts nothing and equals $f = 1.0$. Numbers: \cref{tab:kernel-detail}.}
\label{fig:kernel}
\end{figure*}

\Cref{tab:abl-cache} separates storage from eviction and varies $f$.
\begin{itemize}
\item \textbf{Storage gives most of the gain (a).} At 4 bits, all but two long26 problems start at once; eviction adds no slots, but shortens the cache each step reads.
\item \textbf{Eviction trades fidelity for memory, not accuracy (b).} Down to $f = 0.7$, the KL rises but accuracy shows no trend; at $f = 0.6$, one seed is 3.3 points below the full cache.
\item \textbf{Why $f = 0.8$.} We fixed it before these runs. $f = 0.7$ scores higher only within seed variation, at 1.4--2.1$\times$ the KL; it is 1.14$\times$ faster in (b) but 1.01$\times$ with 26 slots.
\item \textbf{Why votes.} They stay closest to the full cache: at $f = 0.8$, random~\citep{randomattention} or oldest-first eviction raises the KL 1.4--2.0$\times$, at similar accuracy (\cref{app:policies}).
\end{itemize}

\subsection{Multi-position attention kernel}
\label{sec:abl-kernel}

\begin{table}[t]
\centering\small
\caption{Row-local execution, switching off one part at a time. Tokens/s: full long26 runs (Qwen3-VL-4B, earlier draft rule; first row: mean of two). 4B tail: two or three rows at 19k--60k tokens (Qwen3-VL-4B). 8B: 11 rows at 5k--10k (Qwen3-8B).}
\label{tab:abl-rowlocal}
\setlength{\tabcolsep}{3pt}
\tabstyle
\begin{tabularx}{\linewidth}{lCcCC}
\toprule
 & & & \multicolumn{2}{c}{\textbf{GPU ms per step$\,\downarrow$}} \\
\cmidrule(l){4-5}
 & \textbf{Slots} & \textbf{Tokens/s$\,\uparrow$} & \textbf{4B tail} & \textbf{8B} \\
\midrule
\oursrow\textbf{\sys} & 26 & \goodcell{664.7} & \goodcell{17.5} & 23.3 \\
\quad 8 fixed splits & 26 & 645.4 & 17.7 & 24.6 \\
\quad no idle-row skip & 26 & 610.0 & 22.5 & 23.3 \\
\quad no prefetch & 26 & 641.2 & 17.8 & 23.6 \\
\quad all three off & 26 & 523.7 & 28.7 & 25.0 \\
\quad 24 slots & 24 & 603.7 & -- & -- \\
\bottomrule
\end{tabularx}
\end{table}

Our kernel computes attention for every position of a step in one pass over the row's cache: for each KV head, four query heads at four positions form the 16 rows of one tensor-core MMA (\cref{sec:system}). \Cref{fig:kernel} times the decoding step alone against BitDecoding~\citep{bitdecoding}, a 4-bit attention kernel with tensor-core dequantization, and adds one design point per bar.
\begin{itemize}
\item \textbf{Protocol:} on one exclusive GPU, we hand over to the serving engine at a given context length and time 512 batch steps. BitDecoding (4-bit, group 128) keeps its authors' kernels and decoding logic, at its fastest setting, inside the shell our engine uses: the same fused layers, replayed as a CUDA graph. The shell makes it 1.20--1.28$\times$ faster.

Our rows with drafts pad each step to four positions, as the exact system does; the one-position row computes one. Two runs at each length agree within 2\%. BitDecoding's steps leave out the output head, sampling and reading tokens back, which ours include.
\item \textbf{Memory:} slot counts for BitDecoding and for our $f = 1.0$ come from a model with a 27~GiB cap on cache state. Our $f = 0.8$ gets the same measured engine memory as our $f = 1.0$. Our peaks (34.1--38.8~GB) include per-slot buffers and sampler state that BitDecoding's do not (33.9--35.1~GB).
\item \textbf{Row lengths:} the timed window ends when the first row reaches the given context. BitDecoding's rows, and ours with one position per step, are all at that length or within a few hundred tokens of it.

With drafts, rows advance at different speeds, so ours are shorter on average: 0.86 of the nominal length at 8k, 0.74 at 16k, 0.88--0.93 at 24k and 32k, and 0.95--0.96 at 48k and 64k. We therefore also time BitDecoding at our mean row length, and give both ratios.
\item \textbf{BitDecoding's outputs:} timing does not check outputs, so we checked them separately.
  \begin{itemize}
  \item On real keys and values from our chains, at the slot counts of \cref{tab:kernel-detail}, its kernels sporadically return NaN for a whole (row, head) output vector. This happens at every length we tested, under both its fastest and its default setting, in up to 6 of 20 repeated calls on identical inputs.
  \item The outputs that are finite match an exact 4-bit emulation (median relative difference 0.3--0.7\%).
  \item The authors' end-to-end script also fails at batch 20.
  \end{itemize}
  We therefore compare only speed.
\end{itemize}

\paragraph{Results (\cref{fig:kernel}).}
\begin{itemize}
\item \textbf{One position per step.} Alone, our kernel is slower than BitDecoding, mostly because fewer rows fit: each also carries bf16 segments and a residual.
\item \textbf{Several positions per step} give most of the speedup, more so on longer contexts. At equal row length, \sys{} overtakes BitDecoding between 16k and 24k.
\item \textbf{Drafts alone do not help.} BitDecoding's kernel has no causal mask between positions, so an exact two-position step reads the cache twice.
\end{itemize}

\begin{table}[t]
\centering\small
\caption{Where the speedup comes from. (a) GPU memory read per generated token, cache and weights. (b) Bytes the attention kernels read per second; the GPU's peak is 1.56~TB/s.}
\label{tab:abl-bytes}
\setlength{\tabcolsep}{3pt}
\tabstyle
\begin{tabularx}{\linewidth}{lCCCC}
\toprule
\textbf{Context} & \textbf{16k} & \textbf{32k} & \textbf{48k} & \textbf{64k} \\
\midrule
\tabgroup{5}{(a) GB read per generated token$\,\downarrow$} \\
BitDecoding & 0.87 & 1.71 & 2.54 & 3.34 \\
Ours, one position per step & 1.00 & 1.83 & 2.68 & 3.50 \\
\quad + up to four positions & 0.57 & 0.91 & 1.25 & 1.53 \\
\oursrow\quad + eviction: \textbf{\sys} & \goodcell{0.57} & \goodcell{0.80} & \goodcell{0.98} & \goodcell{1.18} \\
\midrule
\tabgroup{5}{(b) Attention bandwidth (TB/s)$\,\uparrow$} \\
BitDecoding & 1.19 & 1.14 & 1.18 & 1.13 \\
Ours, one position per step & 0.85 & 0.92 & 0.95 & 0.95 \\
\quad + up to four positions & 0.72 & 0.81 & 0.86 & 0.85 \\
\oursrow\quad + eviction: \textbf{\sys} & 0.72 & 0.82 & 0.82 & 0.84 \\
\bottomrule
\end{tabularx}
\end{table}

\paragraph{Where the speedup comes from (\cref{tab:abl-bytes}).}
Verifying more positions per read uses arithmetic that is otherwise idle: even with 16 query rows, attention over the 4-bit pool needs about 60 operations per byte read, and the GPU can do about 200. Two opposing factors set the speedup.
\begin{itemize}
\item \textbf{Fewer bytes per token.} A step reads the cache and the weights once for all its positions, which roughly halves the bytes per token; eviction cuts them further. These counts are within 2.4\% of the DRAM reads that Nsight Compute measures.
\item \textbf{Slower reads.} Our kernels reach at most 61\% of the GPU's peak bandwidth, less than BitDecoding's, and attention takes 66--76\% of a step. At 64k and equal length, 2.8$\times$ fewer bytes per token thus give about 2.0$\times$ the throughput.
\end{itemize}
Votes are cast in the same pass and add under 1\% per layer at 32k with two rows voting, or 7\% if every row votes at once. The kernel's other design points are not ablated separately.

\subsection{Row-local execution}
\label{sec:abl-rowlocal}
Invariance makes each row's output depend only on that row (\cref{prop:rules}), so the engine schedules each row on its own. A row sizes its attention splits by its own pool length, a row that does not advance in a step skips attention, and a row that must give up its pages is swapped to host memory rather than recomputed (\cref{sec:engine}). \Cref{tab:abl-rowlocal} gives their effect on speed.

\begin{itemize}
\item \textbf{Together,} the three parts speed up long26 by 1.27$\times$; they overlap, so removing one costs less.
\item \textbf{Skipping idle rows matters most.} With three of 24 slots running and eight fixed splits, only 192 of 1,536 thread blocks have work.
\item \textbf{Per-row splits and prefetch} gain little end to end, but splits keep the tail step at 17.1--17.9~ms from 19k to 60k tokens, where eight fixed splits rise from 16.4 to 18.9.
\item \textbf{Steady state.} With all rows running, the gain is only 7\% at 32k and 4\% at 64k.
\end{itemize}
Removing the skip or the prefetch changes no output; a different split count changes the rounding, and so the chains.

\section{Limitations}
\label{sec:limits}

\begin{itemize}
\item \textbf{Fixed slot count.} On Qwen3-8B, no output is the same with 16, 24 and 32 slots, because the slot count, unlike the load, can change the dense GEMM's kernel. Offline and deployed outputs match only at the same count; SGLang needs no such setting while memory suffices (\cref{app:other-systems}).
\item \textbf{Where others are faster.} On short chains vLLM's fastest configuration is faster than \sys{}, slightly on Qwen3-8B and more on Qwen3-1.7B rollouts (\cref{sec:rl}). It also has lower latency at low request rates (\cref{sec:online}). Up to 16k tokens of context, a dedicated 4-bit kernel decodes faster.
\item \textbf{Small problem sets.} With 60--63 problems per set, we cannot rule out an accuracy loss of a few points, above all on the longest chains (\cref{sec:eval-quality}).
\item \textbf{Not evaluated:} models above 14B, GPUs other than the A100, tensor parallelism, draft models and tree drafts (\cref{prop:exact} covers any drafter), and a full RL run.
\end{itemize}

\section{Conclusion}
Compressed caches, speculative decoding and dynamic scheduling all speed up long reasoning chains, but combined as usual they make outputs, and even answers, depend on the schedule. \sys{} designs the whole system around schedule invariance: a handful of cheap rules make speculation exact, and rows can be batched, paused, swapped and moved without changing their outputs.

\sys{} stays within 1.1 points of a full cache in seed-averaged accuracy. On long chains under memory pressure, this reproducible system is 1.1--1.3$\times$ as fast as a production engine's fastest, non-reproducible mode.

\section*{Impact Statement}
This paper presents work whose goal is to advance the field of Machine Learning. There are many potential societal consequences of our work, none which we feel must be specifically highlighted here.

One direct consequence is positive for accountability: with schedule invariance, the answer a served model gives to a request no longer depends on which other requests shared the batch, so outputs can be reproduced and audited.

\bibliography{refs}
\bibliographystyle{icml2027}

\newpage
\appendix
\onecolumn
\section{Proofs}
\label{app:proofs}

\begin{proof}[Proof of \cref{prop:exact}]
By induction on $p$. Suppose the engine and one-token-per-step decoding of $\pC$ have committed the same prefix $x_{<p}$ of a row. By \cref{def:invariance}, both compute the same logits $\ell_p$ for position $p$, in whichever step they reach it, and hence the same $\hat{x}_p$, because $u(\mathrm{seed}, r, p)$ does not depend on the schedule.

The token committed at $p$ is $\hat{x}_p$ whether or not a draft matched it, so both have now committed the same prefix $x_{\le p}$. By \cref{def:invariance} again, both hold the state $S_p$ after committing it, whatever drafts the step verified and rejected beyond $p$. This completes the induction and covers greedy decoding, where $\mathrm{Sample}$ ignores $u$.

For sampled outputs, $\hat{x}_p$ is a draw from $\pC(\cdot \mid x_{<p})$ with a fresh uniform, so the output is distributed as $\pC$. With a deterministic drafter this is standard speculative sampling: accepting a draft $d$ if and only if $d = \hat{x}_p$ accepts it with probability $\pC(d \mid x_{<p})$ and otherwise commits a draw from $\pC$ restricted to tokens other than $d$.
\end{proof}

\begin{proof}[Proof of \cref{prop:rules}]
R1 and R2 make every transition a function of committed tokens and their absolute positions, applied at fixed positions. Rejected positions leave no trace: they cast no votes, and the K/V entries they wrote are overwritten before any later position reads them. The state after committing $p$ is therefore $S_p$ under any schedule.

R3 guarantees that every logit at $p{+}1$ is computed from the state that token-by-token decoding would hold after $p$: a step never mixes pre- and post-transition state, and votes cast inside a step are read only at the next refresh, which the step does not reach.

R4 makes $g$ evaluate with the same operands in the same order under any schedule: the dense shape is fixed, attention tiles and splits depend only on the row and on absolute positions, and no quantity is shared across rows. The schedule still decides a position's slot, its offset in the step and the drafts beside it, and the proposition assumes that these change no bits.

This assumption does not follow from R4 and can fail: in vLLM's batch-invariant mode, splitting a query changes which fully masked tiles are visited, and thus the rounding~\citep{vosti}. In our tests it always held (\cref{tab:invariance}): the 446 comparisons across tokens per step move positions to other offsets, beside other drafts, and those across slots move rows. R5 fixes the random numbers that \cref{prop:exact} uses. Pausing, swapping or moving a row changes none of these quantities.
\end{proof}

\section{Other end-to-end configurations}
\label{app:e2e-arms}
\Cref{tab:e2e-arms} lists our engine with its own drafter and other cache formats, and vLLM's other configurations.

\paragraph{Concurrency.} vLLM's other limits on running requests give, in tok/s: long26, 558.5 (12 requests), 591.4 (20), and 595.0 and 579.6 in two runs at the default; all 60, 679.6 (24) and 659.9 (32); second set, 649.2 (16) and 652.1 (24); Qwen3-VL-8B, 524.8 (12) and 536.3 (16), and on its 17 long problems 418.8 (12) and 399.8 (8); Ministral-3-14B, 183.3 (default) and 174.1 (4), the best being 6, and on all 60 problems 220.7 (6) and 204.8 (4); Qwen3-8B, 808.4 (24) and 877.7 (32). On all 60 problems with Ministral-3-14B, \sys{} reaches 280.2 with 10 slots and 255.2 with 12; on R1-Distill-Llama-8B it uses 32. With 16 slots it reaches 599.8 on Qwen3-VL-8B and 700.5 on Qwen3-8B. With the earlier draft rule, 24 slots on Qwen3-VL-8B (570.2) are slower than 20 (592.4), and 32 on Qwen3-8B (779.7) are slower than 24 (798.4). In the RL rollouts (\cref{tab:rl}), vLLM runs at its default limit; a limit of 32 takes 7\% longer on DAPO.

\paragraph{CoRun-style baseline.} CoRun~\citep{corun} fixes the decoding shape, prefills requests one at a time and starts a request only if the cache can hold its full length. We reproduce this policy in our engine with an FP8 cache and one token per step; this is not CoRun's implementation. Our page pool then holds five chains of 65,536 tokens, hence five slots, and nothing is preempted or swapped. The 26 long problems give the same tokens alone and among all 60, with and without drafts; those of vLLM's fastest mode at five requests never do. \Cref{sec:eval-speed} compares with the faster of the two without drafts, which is vLLM's. With drafts in our engine, admitting 16 rows and swapping them bit-exactly is 1.34--1.46$\times$ faster than reserving full length, and the 4-bit evicting cache adds 1.59--1.68$\times$.

\paragraph{Repeated runs.} Three long26 speeds are means of two runs: vLLM's fastest mode, 602.6 and 604.1; \sys{} in \cref{tab:abl-cache}, 659.1 and 658.3; and \sys{} in \cref{tab:abl-rowlocal}, 659.7 and 669.7.

\paragraph{Correct answers.} In the runs of \cref{fig:e2e}, from left to right and out of 26, 60, 63, 60, 21 and 60 problems, \sys{} solves 7, 41, 36, 50, 13 and 43; vLLM's fastest mode 10 (9 in the second run), 47, 35, 49, 11 and 42; and its reproducible mode 8, 41, 34, 47, 12 and 42. One seed is too few to separate the systems; \cref{sec:eval-quality} averages over seeds.

\begin{table}[h]
\centering\small
\caption{Other configurations on Qwen3-VL-4B: throughput and correct answers (one seed). A dash: run on long26 only. Our bf16 arm fits 8 slots in the same memory, our FP8 arm 16. $^b$Earlier draft rule (\cref{sec:eval-speed}). $^c$Without CUDA graphs. Further runs: \sys{} with its own drafter reaches 866.5 tokens/s on the second set (36 correct) and 740.1 on Qwen3-8B with 16 slots (42 correct), where $f = 1.0$ gives 661.6$^b$ (41 correct).}
\label{tab:e2e-arms}
\tabstyle
\begin{tabular}{lcccc}
\toprule
 & \multicolumn{2}{c}{\textbf{long26}} & \multicolumn{2}{c}{\textbf{AIME, all 60}} \\
\cmidrule(lr){2-3}\cmidrule(lr){4-5}
\textbf{System} & \textbf{Tokens/s$\,\uparrow$} & \textbf{Correct$\,\uparrow$} & \textbf{Tokens/s$\,\uparrow$} & \textbf{Correct$\,\uparrow$} \\
\midrule
\tabgroup{5}{\sys{} engine} \\
\oursrow$f = 0.8$, vLLM draft rule & \goodcell{658.6} & 7 & \goodcell{806.9} & 41 \\
\oursrow$f = 0.8$, own drafter & \goodcell{672.3} & 7 & \goodcell{817.3} & 41 \\
$f = 1.0$ (4-bit, no eviction) & 605.9 & 9 & 697.9$^b$ & 43 \\
FP8 full cache & 413.6 & 13 & 480.6 & 46 \\
bf16 full cache & 286.6 & 9 & -- & -- \\
CoRun-style: FP8, 5 slots, 1 token per step & 188.0 & 9 & 207.1 & 43 \\
\quad with n-gram drafts & 308.7 & 13 & 329.5 & 47 \\
\midrule
\tabgroup{5}{vLLM} \\
FP8 cache + n-gram (fastest) & 603.4 & 9.5 & 716.8 & 47 \\
FP8 cache, no drafts, at most 5 requests & 282.1 & 12 & 306.4 & 40 \\
int4 cache + n-gram & 162.9 & 11 & -- & -- \\
Batch-invariant, int4 + n-gram$^c$ & 152.2 & 8 & 170.9 & 41 \\
\quad with CPU offload & 147.9 & 8 & 170.3 & 41 \\
\quad at most 11 requests (reproducible) & 78.5 & 8 & 75.4 & 41 \\
\quad bf16 instead of int4, at most 2 requests & 54.2 & 11 & -- & -- \\
\bottomrule
\end{tabular}
\end{table}

\section{Invariance test suite}
\label{app:tests}
We check the engine with one suite. It runs two target chains with 27 evicting refreshes each, at 6 slots, cut at 24,576 tokens, and compares tokens, logit hashes and kept-set hashes for:
\begin{itemize}
\item batch companions swapped;
\item slot changes with a 60-step pause;
\item late admission with a 100-step pause;
\item four tokens per step against one, single row;
\item a deliberately small page pool that forces swaps;
\item the number of exact-sampler fallbacks (always zero).
\end{itemize}
The sampler was also compared with the reference full-vocabulary sampler on real logits: 0 of 524,288 (position, uniform) pairs differ, and the largest total-variation distance per position is $10^{-7}$.

The same suite was run on the in-engine FP8 arm of \cref{sec:eval-speed}, including the forced-swap test (3 swaps out and back), and on Qwen3-VL-8B (batch companions and four against one token per step, two chains of 24,576 tokens). All comparisons were identical, with no sampler fallback. The FP8 arm also gives the 26 long problems the same outputs alone and among all 60.

\section{Invariance comparisons in detail}
\label{app:invariance}
\Cref{tab:invariance-detail} lists every comparison of \cref{tab:invariance}.

\Cref{tab:naive-detail} gives the two executions of \cref{sec:two-schedules} with naive eviction. They also differ in request order and slots, but any divergence comes from eviction, because the naive variant keeps the packing cut, R4 and R5: all 177 chains that never evict are identical. Both executions run without CUDA graphs.

\begin{table}[h]
\centering\small
\caption{Naive eviction under two schedules, 60 AIME problems per model (R1-Distill-Llama-8B: 123 AIME and HMMT problems). Length difference: mean over the evicting chains. Flipped: answers right in one execution and wrong in the other.}
\label{tab:naive-detail}
\tabstyle
\begin{tabular}{lccccccc}
\toprule
 & & & \textbf{First difference} & \textbf{Length difference} & & \multicolumn{2}{c}{\textbf{Solved}} \\
\cmidrule(lr){7-8}
\textbf{Model} & \textbf{Evicting} & \textbf{Diverged} & \textbf{at token} & \textbf{(tokens)} & \textbf{Flipped} & \textbf{First} & \textbf{Second} \\
\midrule
Qwen3-VL-4B & 45 & \badtext{45} & 17,665--18,019 & 5,222 & \badtext{3} & 45 & 42 \\
Qwen3-VL-8B & 39 & \badtext{38} & 17,665--18,144 & 4,674 & \badtext{4} & 50 & 48 \\
Ministral-3-14B & 42 & \badtext{42} & 17,674--18,298 & 5,595 & \badtext{5} & 51 & 52 \\
Qwen3-8B & 27 & \badtext{25} & 17,668--17,976 & 2,458 & \badtext{2} & 41 & 41 \\
R1-Distill-Llama-8B & 33 & \badtext{32} & 17,669--51,891 & 5,693 & 0 & 42 & 42 \\
\bottomrule
\end{tabular}
\end{table}

For keys\_values we use its recency-evicting cache with 256 slots, Qwen3-8B in fp32 as the target, Qwen3-0.6B proposing four drafts per step, greedy decoding, and eight AIME prompts of 2,048 generated tokens each. Eviction starts at tokens 178--205, and outputs diverge at tokens 188--777. The 16 chains of \cref{tab:repro} use 4,096 slots, keep the whole prompt, and run to the end or to 16,384 tokens; eviction starts at tokens 3,874--4,041, and 6 chains diverge, at tokens 4,051--13,757. The library writes a step's drafts into the cache before attention, so they displace the oldest tokens, which token-by-token decoding would still see: even eviction without scores breaks exactness.

\paragraph{Cost of R1--R3 (\cref{sec:abl-exact}).} We run long26 once with these rules and once without, back to back on one GPU. Both runs are forced to the same output tokens and draft from them with the usual rule, so they differ only in the rules. R4 and R5 stay on, and both runs go without CUDA graphs, which our engine supports only with its own rules. Throughput is 630.2 against 650.9~tokens/s, and 631.3 against 650.0 in reverse order. Accepted tokens per row step are 1.712 against 1.723; offline replay of the drafter gives a drop of 0.66\% on Qwen3-VL-4B and 0.74\% on Qwen3-8B.

\paragraph{Single-rule runs.} Those of \cref{fig:ablation} use a batch of 20 and stop at 24,576 tokens (R1, R2), 32,768 (R3) or 4,096 (R4, R5). They and the naive rollouts of \cref{tab:abl-rl} also run without CUDA graphs. That does not cause the divergence: until eviction starts, the runs without R1, R2 or the refresh cut match the graph run bit for bit.

All 20 chains have diverged by token 2,513 without the packing cut, 873 without padding and 86 with randomness keyed by slot and step. Without either cut of R3, changing only the batch companions leaves outputs identical, so the two cuts protect only against changes in step width. The same holds for naive eviction as a whole: on 12 problems of up to 24,576 tokens, changing only the companions changes no output.

\begin{table}[h]
\centering\small
\caption{Invariance comparisons, one per row. Chains: chains compared; evicting: of these, chains long enough to evict. Rescoring rows compare per-token log-probabilities of a teacher-forced pass with those reported at sampling. Qwen3-VL-2B: RL-style rollouts at temperature 1 with full-vocabulary sampling, 32,768-token cap.}
\label{tab:invariance-detail}
\tabstyle
\resizebox{\linewidth}{!}{%
\begin{tabular}{llccl}
\toprule
\textbf{Schedule change} & \textbf{Run} & \textbf{Chains} & \textbf{Evicting} & \textbf{Notes} \\
\midrule
\tabgroup{5}{Qwen3-VL-4B} \\
Batch companions, 20 slots, greedy & controlled & 14 & 14 & \multirow{2}{*}{up to 32,768 tokens; also kept-set and logit hashes} \\
4 vs 1 tokens per step, 20 slots, greedy & controlled & 20 & 20 & \\
Slot move with a 60-step pause & controlled & 2 & 2 & 27 evicting refreshes per chain \\
Late admission with a 100-step pause & controlled & 2 & 2 & 27 evicting refreshes per chain \\
Small page pool (forced swaps) vs ample & controlled & 2 & 2 & 3 swaps out and back \\
4 vs 1 tokens per step, order and slots reversed & full, all 60 & 60 & 45 & 2.10M tokens (\cref{sec:two-schedules}) \\
Same problem in two workloads, 24 slots & full, long26 & 26 & 26 & 1.45M tokens \\
Two drafters & full, long26 & 26 & 26 & \\
Two drafters & full, all 60 & 60 & 45 & 2.10M tokens \\
Two drafters & full, second set & 63 & 52 & AIME 2026 + HMMT 2026 \\
Two GPUs & full, long26 & 26 & 26 & \\
Two GPUs & full, all 60 & 60 & 45 & \\
Online serving: 12 other loads on two traces, each vs 0.48 requests/min & full, all 60 & 720 & 540 & 2.10M tokens per run; up to 27 swaps \\
Smaller memory budget & full, both sets & 123 & 97 & 31 $\to$ 38 swaps \\
\midrule
\tabgroup{5}{Qwen3-VL-8B} \\
Batch companions & controlled & 2 & 2 & \multirow{2}{*}{24,576 tokens each; also kept-set hashes} \\
4 vs 1 tokens per step & controlled & 1 & 1 & \\
Two GPUs, 24 slots & full, all 60 & 60 & 35 & \\
Two GPUs, 20 slots & full, all 60 & 60 & 39 & 1.77M tokens; slot count fixed before the rerun \\
4 vs 1 tokens per step, order and slots reversed & full, all 60 & 60 & 39 & 1.77M tokens \\
Same problem in two workloads & full, 17 long & 17 & 17 & 0.83M tokens \\
Smaller memory budget & full, all 60 & 60 & 39 & 15 $\to$ 26 swaps \\
\midrule
\tabgroup{5}{Ministral-3-14B} \\
4 vs 1 tokens per step, order and slots reversed & full, all 60 & 60 & 42 & 1.72M tokens \\
Same problem in two workloads & full, 21 long & 21 & 21 & 0.95M tokens \\
\midrule
\tabgroup{5}{Qwen3-8B} \\
4 vs 1 tokens per step & full, all 60 & 60 & 27 & \multirow{4}{*}{1.04M tokens} \\
Request order and slots reversed & full, all 60 & 60 & 27 & \\
Two GPUs & full, all 60 & 60 & 27 & \\
Two drafters & full, all 60 & 60 & 27 & \\
\midrule
\tabgroup{5}{R1-Distill-Llama-8B} \\
4 vs 1 tokens per step & full, all 60 & 60 & 19 & \multirow{2}{*}{0.84M tokens} \\
Request order and slots reversed & full, all 60 & 60 & 19 & \\
4 vs 1 tokens per step, order and slots reversed & full, 123 problems & 123 & 33 & 2.00M tokens \\
Same problem in two workloads & full, 24 long & 24 & 14 & 0.57M tokens \\
Smaller memory budget & full, 123 problems & 123 & 33 & 65 $\to$ 125 swaps \\
\midrule
\tabgroup{5}{Qwen3-VL-2B} \\
Batch companions (X vs Y) & controlled & 2 & 2 & \multirow{2}{*}{32,768 tokens each; tokens and log-prob bits} \\
4 vs 1 tokens per step & controlled & 2 & 2 & \\
Rescoring, slots reversed, forced step widths & controlled & 8 & 7 & log-prob bits \\
Two drafters & full, DAPO 64 $\times$ 8 & 512 & 396 & 12.8M tokens \\
Rescoring, slots reversed, forced step widths & full, DAPO 64 $\times$ 8 & 512 & 396 & log-prob bits, 12.8M tokens \\
Rescoring, slots reversed, forced step widths & full, AIME/HMMT 64 $\times$ 8 & 512 & 474 & log-prob bits, 15.5M tokens \\
Smaller memory budget & full, both sets & 1,024 & 870 & 240 $\to$ 342 swaps \\
\bottomrule
\end{tabular}}
\end{table}

\section{Eviction policies}
\label{app:policies}
\Cref{tab:policies} compares votes with policies that ignore them, on Qwen3-VL-4B at $f = 0.8$ with the same units and refresh positions. Random eviction redraws the kept units uniformly at every refresh, as Random Attention~\citep{randomattention} does for tokens in each head. The first three policies also keep the residual, which is chosen by attention scores; the last one replaces it with one more random unit, so that it takes the same memory and uses no scores.

\begin{table}[h]
\centering\small
\caption{Eviction policies at $f = 0.8$ on Qwen3-VL-4B. KL to a full cache: mean over 60 long chains, at tokens 36,000--37,023 and 48,000--49,023. Accuracy: 60 AIME problems over seven seeds; a bf16 full cache scores 74.5.}
\label{tab:policies}
\tabstyle
\begin{tabular}{lccc}
\toprule
\textbf{Policy} & \textbf{KL ($10^{-3}$~nats)$\,\downarrow$} & \textbf{Relative to votes$\,\downarrow$} & \textbf{Accuracy$\,\uparrow$} \\
\midrule
\oursrow\textbf{Votes (\sys)} & \textbf{3.72} & \textbf{1.00$\boldsymbol{\times}$} & 73.8 \\
Random & 5.09 & 1.37$\times$ & 72.9 \\
Oldest first & 7.51 & 2.02$\times$ & 73.8 \\
Random, no residual, one more unit & 6.60 & 1.77$\times$ & \textbf{75.0} \\
\bottomrule
\end{tabular}
\end{table}

\begin{itemize}
\item \textbf{Fidelity.} We first ran 24 chains, which did not separate random eviction from votes (1.25$\times$ the KL), and then 36 chains on new problems, which did (1.49$\times$). Oldest-first (1.87$\times$ and 2.17$\times$) and random eviction without scores (1.47$\times$ and 2.09$\times$) are worse in both batches. Random draws are averaged over three seeds.
\item \textbf{Smaller $f$.} The advantage is specific to mild eviction: on the first 24 chains, random eviction has 0.92$\times$ the KL of votes at $f = 0.5$ and 1.07$\times$ at $f = 0.25$, which does not separate them.
\item \textbf{Accuracy.} The four policies lie within 2.1 points of each other, inside the variation between seeds.
\item \textbf{Reproducibility.} The rules do not depend on the policy. With draws keyed by request and position, random eviction gives bit-identical outputs, kept sets and logits under two schedules on all 16 chains tested, of 24,576 tokens each.
\end{itemize}

\section{Kernel comparison in numbers}
\label{app:kernel}
\Cref{tab:kernel-detail} gives the numbers of \cref{fig:kernel} and the slot counts they were measured with. BitDecoding was run with two-position drafts at 32k and 48k only.

\begin{table}[h]
\centering\small
\caption{Decoding throughput relative to BitDecoding, the numbers behind \cref{fig:kernel}, and the batch slots of each arm.}
\label{tab:kernel-detail}
\tabstyle
\begin{tabular}{lcccccc}
\toprule
\textbf{Context} & \textbf{8k} & \textbf{16k} & \textbf{24k} & \textbf{32k} & \textbf{48k} & \textbf{64k} \\
\midrule
\tabgroup{7}{Relative throughput$\,\uparrow$} \\
BitDecoding & 1.00 & 1.00 & 1.00 & 1.00 & 1.00 & 1.00 \\
\quad without fused layers and CUDA graphs & 0.82 & 0.81 & 0.83 & 0.82 & 0.78 & 0.80 \\
\quad + two-position drafts & -- & -- & -- & 0.85 & 0.89 & -- \\
Our kernel, one position per step ($f = 1.0$) & 0.54 & 0.71 & 0.78 & 0.84 & 0.86 & 0.88 \\
\quad + up to four positions per step & 0.74 & 1.15 & 1.29 & 1.46 & 1.73 & 1.92 \\
\oursrow\quad + eviction ($f = 0.8$): \textbf{\sys} & 0.74 & \goodcell{1.15} & \goodcell{1.43} & \goodcell{1.59} & \goodcell{1.96} & \goodcell{2.10} \\
\oursrow\quad \textbf{\sys} at equal row length & 0.68 & 0.95 & \goodcell{1.36} & \goodcell{1.47} & \goodcell{1.89} & \goodcell{1.98} \\
\midrule
\tabgroup{7}{Batch slots} \\
BitDecoding & 79 & 42 & 28 & 21 & 14 & 11 \\
Our kernel ($f = 1.0$) & 48 & 32 & 25 & 19 & 13 & 10 \\
\oursrow\textbf{\sys} ($f = 0.8$) & 48 & 32 & 27 & 21 & 15 & 11 \\
\bottomrule
\end{tabular}
\end{table}

\section{Reproducibility of vLLM and SGLang}
\label{app:other-systems}
In both engines' reproducible modes, we saw long chains change only in runs that preempt requests.

\paragraph{vLLM.}
In vLLM~0.32.0's fastest mode, none of the 26 problems shared by the long26 and all-60 workloads agrees; they first differ after 30--249 tokens, as expected without batch invariance.

With \texttt{VLLM\_BATCH\_INVARIANT=1}, an int4 cache and n-gram drafts, 23 of the 26 agree, and the other three differ from token 16,747, 33,844 and 43,128. Preemption is the cause:
\begin{itemize}
\item vLLM preempts 10 times in long26 and 43 times in all 60. Run without preemption, each of the three problems gives exactly the output of one of the two runs, so the other run had left the common path.
\item At most 11 chains fit in the cache at full length. With that limit on running requests nothing is preempted, all 26 agree, and the other 23 outputs are the same as without the limit.
\item Swapping instead of recomputing helps little. With vLLM's CPU offload (24~GiB) and no limit, vLLM preempts 17 and 81 times and loads saved blocks back, and 24 of the 26 agree. Against the runs with the limit, 25 of 26 chains and 58 of all 60 are identical; the other three differ from token 35,746, 15,181 and 24,528, and no answer flips. We have not found the cause, nor tested the on-preemption policy that vLLM~0.36.0 adds.
\end{itemize}

\paragraph{SGLang.}
In SGLang's deterministic mode, the first differences on long chains come soon after the KV pool fills and requests start to be retracted, at about 3,000 generated tokens per request in all 60 and 7,200 in long26. On three of these problems, up to 12,000 tokens:
\begin{itemize}
\item With an ample pool and no retraction, outputs are bit-identical with 3, 8, 13 or 43 concurrent requests, so neither companions nor batch size change them.
\item With a pool small enough to force retraction, all five retracted runs diverge 20--620 tokens after their first retraction; the one that is never retracted stays identical.
\item Runs without memory pressure diverge from the original all-60 run at exactly the tokens where it diverged from long26, so each original run left the common path after being retracted.
\item On the full chains, three requests fit at full length. With that limit nothing is retracted, and all 26 problems agree.
\end{itemize}
A retracted request is recomputed through prefill, which presumably does not reproduce the KV that decoding wrote bit for bit; we did not confirm this in SGLang's source. \sys{} never recomputes (\cref{sec:engine}).

\paragraph{Speed of vLLM's batch-invariant mode.}
On A100 the mode supports bf16 and int4 caches, but not FP8. We use int4, which holds almost four times as many tokens as bf16 and is faster (\cref{tab:e2e-arms}). The mode itself costs little: with the same int4 cache, long26 runs at 162.9~tok/s by default and at 152.2 in this mode, there without CUDA graphs. Graphs make the runs with a limit only 1--4\% faster and change no output on the six sets of \cref{fig:e2e}. The mode's matmul is untuned on A100~\citep{vllmtune}, and an issue reports decoding 2--3$\times$ slower than with the mode off~\citep{vllmissue}; with int4 we do not see such a slowdown. The int4 attention kernel is slow: on long chains a step takes 200--300~ms almost regardless of how many requests run, so limiting them to 11 halves the throughput.

\section{Early overwrites in LongFlow's released code}
\label{app:longflow}
We run LongFlow's released code unchanged, in the float16 precision it uses. Stored tokens start to be overwritten long before the budget is full.

At every step, each layer writes the next token to the slot with the lowest score. An empty slot scores zero, so empty slots should be filled first. The score of a stored token is a sum over attention heads divided by the number of heads times the head dimension (4,096 for Qwen3-VL-4B). In float16, the smallest sums underflow to zero in this division; the token then looks like an empty slot and can be overwritten.

On two long AIME problems with a budget of 4,096 tokens, this happens 507 and 829 times over the 36 layers in the first 1,600 steps (0.9\% and 1.4\% of all writes), although the budget would be full only at step 3,587. We inspected the 36 overwrites of the first 300 steps: each hit a token whose score became zero in the division, while empty slots were available.

The LongFlow results in \cref{tab:repro,tab:baselines} are therefore those of the released code, which drops some tokens earlier than the method intends. We did not measure how much accuracy this costs.

\section{Experimental details}
\label{app:details}
\begin{itemize}
\item \textbf{CPU isolation.} No other job ran on the four logical cores of a timed run.
\item \textbf{Grading.} Answers are extracted from the text up to EOS; a truncated chain counts as wrong.
\item \textbf{Compression baselines} (\cref{tab:baselines}). R-KV's similarity step needs $O(S^2)$ memory, so a budget above 65\% of our memory does not fit on a 40~GB GPU. R-KV and KIVI-2 serve one request at a time and ran for one night on four GPUs, in the order of a hash of the problem identifiers. R-KV's truncated chains do not degenerate into repetition: they keep re-verifying intermediate results without concluding. The wiring check uses a budget of 40,960 tokens and 3--8 problems per baseline; no chain is truncated.
\item \textbf{vLLM settings.} vLLM 0.32.0 (release wheel) for speed and reproducibility; the accuracy references of \cref{sec:eval-quality} were generated with vLLM 0.19.1. Offline \texttt{LLM} API, \texttt{dtype=bfloat16}, \texttt{gpu\_memory\_utilization=0.90}, \texttt{max\_model\_len} = prompt length + 65,536 + 64 (Qwen3-8B: 40,960), image and video inputs disabled for the Qwen3-VL models. Other engine arguments keep their defaults, except \texttt{max\_num\_seqs} (\cref{app:e2e-arms}) and those listed below. Sampling parameters are the models' defaults.
  \begin{itemize}
  \item \textbf{Per-request seeds:} a hash of the problem identifier; for the 4B AIME runs of \cref{sec:eval-quality}, the submission index.
  \item \textbf{Arms:}
    \begin{itemize}
    \item bf16 cache: \texttt{kv\_cache\_dtype=auto}; FP8 cache: \texttt{fp8} with default scales.
    \item n-gram speculation: \texttt{speculative\_config = \{method: ngram\_gpu, num\_speculative\_tokens: 3, prompt\_lookup\_max: 4, prompt\_lookup\_min: 2\}}.
    \item Reproducible mode: \texttt{VLLM\_BATCH\_INVARIANT=1} in the environment, n-gram speculation as above, \texttt{kv\_cache\_dtype=int4\_per\_token\_head}, \texttt{attention\_backend=TRITON\_ATTN}, and \texttt{max\_num\_seqs} 11 (Qwen3-VL-4B), 7 (Qwen3-VL-8B), 3 (Ministral-3-14B) or 12 (Qwen3-8B). We use CUDA graphs without compilation (\texttt{VLLM\_USE\_BREAKABLE\_CUDAGRAPH=1}), because compiled runs of this mode differed between processes in our tests of vLLM~0.19.1. The runs without a request limit in \cref{tab:repro} set \texttt{enforce\_eager=True} instead, which turns off both.
    \item CPU offload: the reproducible mode without a request limit, with \texttt{VLLM\_USE\_SIMPLE\_KV\_OFFLOAD=1}, \texttt{kv\_offloading\_size=24} and lazy storing, which also saves generated tokens; vLLM's default connector saves only prompts.
    \end{itemize}
  \end{itemize}
\item \textbf{Ministral 3} scales queries by position from token 16,384 on. vLLM 0.32.0 does not read this from the Hugging Face configuration, so we add it there; log-probabilities then match the reference on both sides of that position.
\end{itemize}

\section{Grading}
\label{app:grading}
\begin{itemize}
\item \textbf{AIME.} AIME answers are integers, and we compare them exactly. On the first set, two answers given as sums, $288+5=293$ and $657+64=721$, fail this comparison; we count them as correct.
\item \textbf{HMMT.} HMMT answers can be expressions. A problem counts as correct if the extracted answer matches the reference as a string, or if both parse to expressions whose symbolic difference is zero, or whose values agree to $10^{-9}$ relative. Parsing uses SymPy's LaTeX parser; $\pi$ is substituted after parsing.
\item \textbf{Manual check (second set).} Of 23 cases, 10 were graded correct for only one system, 11 only by symbolic equivalence, and 2 failed to parse. Two of the ten are grader errors, one against each system, which cancel in the paired difference.
\end{itemize}

\section{Per-request latency}
\label{app:latency}
\Cref{tab:latency} gives per-request latencies on Qwen3-VL-4B.
\begin{itemize}
\item \textbf{Our engine} records admission and completion times. Time per output token (TPOT) runs from the first token to completion.
\item \textbf{vLLM's records} keep only completion times. For vLLM we therefore report completion time over output length, an upper bound that includes queueing and prefill.
\item \textbf{Queueing.} With 24 slots, two requests wait on long26, and on all 60 problems our median time to first token is 309~s.
\item \textbf{Whole set.} \sys{} completes long26 1.03$\times$ and all 60 problems 1.09$\times$ as fast as vLLM's fastest mode. This is less than its lead in throughput (1.09$\times$ and 1.13$\times$), because its sampled chains are 6\% and 3\% longer in total.
\end{itemize}

\begin{table}[h]
\centering\small
\caption{Per-request latency on Qwen3-VL-4B (one run each). TPOT in ms; completion time in seconds from submission. vLLM's TPOT is an upper bound (completion time over output length). Green: \sys{} completes earlier than both vLLM modes.}
\label{tab:latency}
\tabstyle
\begin{tabular}{lcccccc}
\toprule
 & \multicolumn{3}{c}{\textbf{TPOT (ms)$\,\downarrow$}} & \multicolumn{3}{c}{\textbf{Completion (s)$\,\downarrow$}} \\
\cmidrule(lr){2-4}\cmidrule(lr){5-7}
\textbf{System} & \textbf{p50} & \textbf{p90} & \textbf{p99} & \textbf{p50} & \textbf{p90} & \textbf{max} \\
\midrule
\tabgroup{7}{long26} \\
vLLM, FP8 + n-gram & $\le$20.1 & $\le$38.1 & $\le$46.7 & 1256 & 2190 & 2268 \\
vLLM, batch-invariant & $\le$162.5 & $\le$259.9 & $\le$332.6 & 6452 & 14676 & 17034 \\
\oursrow\textbf{\sys{} (ours)} & 22.6 & 27.3 & 35.9 & 1439 & \goodcell{1787} & \goodcell{2204} \\
\midrule
\tabgroup{7}{AIME, all 60} \\
vLLM, FP8 + n-gram & $\le$36.2 & $\le$94.0 & $\le$133.9 & 1445 & 2518 & 2848 \\
vLLM, batch-invariant & $\le$293.1 & $\le$925.3 & $\le$2278.3 & 12008 & 21206 & 27486 \\
\oursrow\textbf{\sys{} (ours)} & 22.3 & 27.6 & 44.9 & \goodcell{1248} & \goodcell{2223} & \goodcell{2603} \\
\bottomrule
\end{tabular}
\end{table}

\section{Online serving}
\label{app:online}
\Cref{tab:online-full} gives the online-serving runs of \cref{sec:online}.
\begin{itemize}
\item \textbf{Protocol.} Both systems serve the 60 AIME problems with Qwen3-VL-4B, seeds keyed by problem and a 65,536-token cap. Arrivals follow a Poisson trace scaled to eight rates; a ninth run (``offline'') submits everything at once. A second trace repeats four of the rates around the crossover. \sys{} uses 24 slots; vLLM uses its fastest configuration, driven in process with requests added between steps. Our page pool has 547 pages up to 1.16 requests per minute on the first trace and offline, and 519, sized to vLLM's peak memory, in the other runs.
\item \textbf{Timing.} TPOT is measured in both systems, from a request's first token to its completion; first-token and completion times run from its scheduled arrival.
\item \textbf{Offline.} \sys{} is 1.18$\times$ as fast. vLLM is 5\% slower in this in-process driver than in \cref{fig:e2e}, which we use for offline comparisons.
\item \textbf{Slots in use.} Of our 24 slots, 3.5 are in use on average at 0.48 requests per minute, 18.6 at 2.90 and 18.1 offline.
\item \textbf{Queueing.} Up to 1.45 requests per minute on the first trace, no request waits for a slot in \sys. At 2.90, 24 of our requests and 18 of vLLM's wait more than a second for their first token, ours longer. Offline, our median wait is 316~s.
\item \textbf{Accuracy.} \sys's 60 outputs are bit-identical in all 13 runs and solve 41 problems each time. None of vLLM's outputs is the same in all of them; it solves between 38 and 47.
\end{itemize}

\begin{table}[h]
\centering\small
\caption{Online serving, full percentiles (Qwen3-VL-4B, 60 AIME problems, one run each). TTFT and completion in seconds from scheduled arrival, TPOT in ms. Our page events: page-guard interventions (pauses or swaps) and peak pages in use. Bold: the better of the two systems, on green when it is \sys.}
\label{tab:online-full}
\tabstyle
\resizebox{\linewidth}{!}{%
\begin{tabular}{llccccccccccc}
\toprule
 & & & \multicolumn{3}{c}{\textbf{TTFT (s)$\,\downarrow$}} & \multicolumn{3}{c}{\textbf{TPOT (ms)$\,\downarrow$}} & \multicolumn{3}{c}{\textbf{Completion (s)$\,\downarrow$}} & \\
\cmidrule(lr){4-6}\cmidrule(lr){7-9}\cmidrule(lr){10-12}
\textbf{Requests/min} & \textbf{System} & \textbf{Tokens/s$\,\uparrow$} & \textbf{p50} & \textbf{p90} & \textbf{p99} & \textbf{p50} & \textbf{p90} & \textbf{p99} & \textbf{p50} & \textbf{p90} & \textbf{p99} & \textbf{Preemptions or page events} \\
\midrule
\tabgroup{13}{First arrival trace} \\
\multirow{2}{*}{0.48} & vLLM & 271.9 & 0.06 & 0.11 & 0.27 & \textbf{9.0} & \textbf{11.3} & \textbf{12.8} & \textbf{310} & \textbf{514} & \textbf{638} & 0 \\
 & \ourscell{\textbf{\sys}} & \goodcell{272.9} & \goodcell{0.03} & \goodcell{0.05} & \goodcell{0.07} & \ourscell{13.3} & \ourscell{15.3} & \ourscell{17.6} & \ourscell{394} & \ourscell{796} & \ourscell{914} & \ourscell{0 events, peak 225} \\
\midrule
\multirow{2}{*}{0.77} & vLLM & 402.4 & 0.08 & 0.12 & 0.15 & \textbf{10.3} & \textbf{14.7} & \textbf{15.9} & \textbf{339} & \textbf{572} & \textbf{755} & 0 \\
 & \ourscell{\textbf{\sys}} & \goodcell{412.5} & \goodcell{0.04} & \goodcell{0.05} & \goodcell{0.08} & \ourscell{14.4} & \ourscell{17.5} & \ourscell{20.2} & \ourscell{437} & \ourscell{880} & \ourscell{1012} & \ourscell{0 events, peak 277} \\
\midrule
\multirow{2}{*}{0.97} & vLLM & \textbf{510.6} & 0.08 & 0.15 & 0.29 & \textbf{12.4} & 18.3 & \textbf{20.7} & \textbf{373} & \textbf{804} & \textbf{1057} & 0 \\
 & \ourscell{\textbf{\sys}} & \ourscell{493.2} & \goodcell{0.04} & \goodcell{0.06} & \goodcell{0.07} & \ourscell{15.6} & \ourscell{18.3} & \ourscell{21.9} & \ourscell{455} & \ourscell{921} & \ourscell{1074} & \ourscell{0 events, peak 337} \\
\midrule
\multirow{2}{*}{1.16} & vLLM & \textbf{612.7} & 0.11 & 0.16 & 0.28 & \textbf{15.6} & \textbf{17.5} & \textbf{20.2} & 490 & \textbf{955} & \textbf{1065} & 0 \\
 & \ourscell{\textbf{\sys}} & \ourscell{561.9} & \goodcell{0.04} & \goodcell{0.05} & \goodcell{0.07} & \ourscell{17.3} & \ourscell{19.9} & \ourscell{22.6} & \ourscell{490} & \ourscell{1010} & \ourscell{1131} & \ourscell{0 events, peak 355} \\
\midrule
\multirow{2}{*}{1.45} & vLLM & \textbf{645.8} & 0.13 & 0.22 & 0.27 & \textbf{18.2} & \textbf{22.2} & 31.0 & \textbf{502} & \textbf{1021} & \textbf{1165} & 10 \\
 & \ourscell{\textbf{\sys}} & \ourscell{644.4} & \goodcell{0.04} & \goodcell{0.06} & \goodcell{0.08} & \ourscell{19.3} & \ourscell{22.6} & \goodcell{24.8} & \ourscell{546} & \ourscell{1132} & \ourscell{1225} & \ourscell{0 events, peak 388} \\
\midrule
\multirow{2}{*}{1.69} & vLLM & 627.3 & 0.16 & 0.25 & \textbf{23.0} & 21.8 & 35.4 & 54.5 & 698 & 1278 & 1480 & 77 \\
 & \ourscell{\textbf{\sys}} & \goodcell{694.0} & \goodcell{0.04} & \goodcell{0.06} & \ourscell{25.0} & \goodcell{20.9} & \goodcell{25.7} & \goodcell{27.3} & \goodcell{614} & \goodcell{1273} & \goodcell{1304} & \ourscell{0 events, peak 488} \\
\midrule
\multirow{2}{*}{1.93} & vLLM & 644.3 & 0.22 & 102.7 & 227.0 & 24.9 & 44.7 & 87.7 & 908 & 1535 & 1671 & 127 \\
 & \ourscell{\textbf{\sys}} & \goodcell{734.2} & \goodcell{0.04} & \goodcell{0.07} & \goodcell{206.8} & \goodcell{22.2} & \goodcell{27.0} & \goodcell{31.4} & \goodcell{661} & \goodcell{1348} & \goodcell{1444} & \ourscell{5 events (4 swaps), peak 519} \\
\midrule
\multirow{2}{*}{2.90} & vLLM & 630.5 & 0.28 & \textbf{86.0} & \textbf{246.2} & 34.2 & 106.4 & 183.5 & 1533 & 2065 & 2314 & 214 \\
 & \ourscell{\textbf{\sys}} & \goodcell{781.3} & \goodcell{0.05} & \ourscell{474.4} & \ourscell{627.8} & \goodcell{24.5} & \goodcell{31.4} & \goodcell{49.0} & \goodcell{997} & \goodcell{1540} & \goodcell{1635} & \ourscell{37 events (27 swaps), peak 519} \\
\midrule
\multirow{2}{*}{Offline} & vLLM & 684.0 & \textbf{0.61} & \textbf{0.69} & \textbf{0.69} & 30.0 & 92.8 & 208.1 & 1463 & 2543 & 2970 & 110 \\
 & \ourscell{\textbf{\sys}} & \goodcell{807.6} & \ourscell{316.2} & \ourscell{1352.2} & \ourscell{1452.3} & \goodcell{22.3} & \goodcell{27.5} & \goodcell{36.9} & \goodcell{1355} & \goodcell{2119} & \goodcell{2600} & \ourscell{20 events (16 swaps), peak 547} \\
\midrule
\tabgroup{13}{Second arrival trace} \\
\multirow{2}{*}{1.16} & vLLM & \textbf{609.7} & 0.13 & 26.7 & 196.2 & 17.7 & 25.0 & 43.9 & 603 & 1149 & 1437 & 15 \\
 & \ourscell{\textbf{\sys}} & \ourscell{587.6} & \goodcell{0.04} & \goodcell{0.06} & \goodcell{0.07} & \goodcell{17.6} & \goodcell{21.4} & \goodcell{24.0} & \goodcell{540} & \goodcell{1084} & \goodcell{1204} & \ourscell{0 events, peak 372} \\
\midrule
\multirow{2}{*}{1.45} & vLLM & 644.9 & 0.16 & 69.0 & 108.8 & 20.4 & 36.2 & 43.2 & 682 & 1251 & 1477 & 79 \\
 & \ourscell{\textbf{\sys}} & \goodcell{660.0} & \goodcell{0.04} & \goodcell{0.06} & \goodcell{8.39} & \goodcell{20.3} & \goodcell{26.1} & \goodcell{28.6} & \goodcell{610} & \goodcell{1227} & \goodcell{1361} & \ourscell{0 events, peak 518} \\
\midrule
\multirow{2}{*}{1.69} & vLLM & 640.2 & 0.13 & 35.1 & 107.1 & \textbf{19.4} & 50.2 & 69.9 & 706 & \textbf{1310} & 1585 & 97 \\
 & \ourscell{\textbf{\sys}} & \goodcell{699.4} & \goodcell{0.04} & \goodcell{1.50} & \goodcell{105.7} & \ourscell{22.7} & \goodcell{29.3} & \goodcell{44.8} & \goodcell{693} & \ourscell{1338} & \goodcell{1471} & \ourscell{17 events (13 swaps), peak 519} \\
\midrule
\multirow{2}{*}{1.93} & vLLM & 646.8 & 0.23 & 292.2 & 451.0 & 25.0 & 52.7 & 110.5 & 982 & 1519 & 1724 & 96 \\
 & \ourscell{\textbf{\sys}} & \goodcell{740.0} & \goodcell{0.04} & \goodcell{105.5} & \goodcell{273.8} & \goodcell{23.2} & \goodcell{30.7} & \goodcell{47.9} & \goodcell{743} & \goodcell{1402} & \goodcell{1515} & \ourscell{29 events (23 swaps), peak 519} \\
\bottomrule
\end{tabular}}
\end{table}

\end{document}